\documentclass[journal]{IEEEtran}
\usepackage{amsmath,amsfonts}
\usepackage{algorithmic}
\usepackage{algorithm}
\usepackage{array}
\usepackage[caption=false,font=normalsize,labelfont=sf,textfont=sf]{subfig}
\usepackage{textcomp}
\usepackage{stfloats}
\usepackage{url}
\usepackage{verbatim}
\usepackage{graphicx}
\usepackage{cite}
\usepackage[hidelinks]{hyperref}
\usepackage{booktabs}
\usepackage{makecell}
\usepackage{multirow}
\usepackage{array} 
\usepackage{tabularx}
\usepackage{balance}
\usepackage{xspace} 
\newcommand{\Ours}{\text{MorphMPC}\xspace}
\begin{document}

\title{\Ours: Morphology-Aware Dexterity Transfer Across Embodiments via Differentiable Contact Model Predictive Control}

\author{Chenchang Li, Wanxin Jin, and Haoyong Yu
\thanks{Chenchang Li and Haoyong Yu are with the Department of Biomedical Engineering, National University of Singapore, Singapore 117583 (e-mail: chenchang.li@u.nus.edu; bieyhy@nus.edu.sg).\emph{(Corresponding author: Haoyong Yu.)}}
\thanks{Wanxin Jin is with the Intelligent Robotics and Interactive Systems (IRIS) Lab, School for Engineering of Matter, Transport and Energy, Arizona State University, Tempe, AZ 85281 USA (e-mail: wanxinjin@gmail.com).}}



\maketitle

\begin{abstract}
Transferring human manipulation demonstrations across robot embodiments offers a scalable alternative to collecting robot-specific demonstrations, but differences in contact geometry and actuation make such transfer challenging. We present \Ours, a morphology-aware framework that formulates adaptive contact assignment and differentiable contact model predictive control as a bilevel optimization problem. The outer level selects human-to-robot correspondences of contact sites based on closed-loop manipulation performance, while the inner level optimizes robot controls through differentiable contact dynamics. The same contact-implicit MPC formulation supports closed-loop execution on hardware without requiring a simulation-trained policy to be transferred or adapted. We evaluate \Ours on 12 simulated manipulation tasks across a four-finger dexterous hand, reduced-finger configurations, and a parallel-jaw gripper. The results show improved task success and tracking accuracy through adaptive contact assignment, particularly when fewer robot fingers are available. Average per-demonstration retargeting time yields an approximately 85$\times$ speedup over the RL-based pipeline. Physical experiments achieve 82.5\% task success, compared with 47.5\% for a fixed-correspondence sampling-based baseline. These results demonstrate the potential to scale human demonstration reuse across robot morphologies within a shared contact-aware control framework.

\end{abstract}


\section{Introduction}
\IEEEPARstart{H}{uman} demonstrations offer a promising route to scalable robot manipulation data generation. As the range of tasks and robot embodiments expands, collecting demonstrations for each task-robot combination becomes increasingly costly~\cite{pmlr-v229-mandlekar23a}. Human demonstrations could reduce this burden by enabling manipulation data to be collected without robot teleoperation and reused across platforms~\cite{lepert2025phantom, TaoT-RSS-25}. Each demonstration captures both the desired object motion and the hand-object interactions that produce it, providing a basis for generating robot manipulation trajectories through hand-object reconstruction and motion retargeting~\cite{MuJ-RSS-26,11128322,singh2025hand}. Scaling this data generation process requires transferring these interactions across different robot hands without extensive adaptation for each task and embodiment.

Transferring manipulation across embodiments is challenging because each robot must establish and maintain effective contacts despite differences in hand morphology. An anthropomorphic hand may reproduce several demonstrated fingertip contacts, whereas a hand with fewer fingers or a parallel-jaw gripper may need a different contact assignment to achieve the same object motion~\cite{chong2021learning}. Even when demonstrated fingertip positions are reachable, tracking them does not guarantee sustained contact or the forces required to move the object as intended given the differences in compliance, friction, and force regulations that affect contact dynamics ~\cite{meattini2022human,pang2023global,huang2023autogenerated}. Contact transfer must therefore account for both the robot's available contact sites and their contact dynamics to support the demonstrated motion.

Many retargeting and transfer pipelines prescribe contact assignments through anatomical matching or manual specification~\cite{li2025maniptrans,mandi2025dexmachina}. Subsequent control optimization improves execution while keeping these assignments fixed. However, the same demonstrated object motion may be achievable through alternative contact assignments that better accommodate the robot's morphology and actuation. Exploring these alternatives is particularly important when the robot has fewer available contact sites than the human hand. We therefore select contact assignments according to the closed-loop manipulation performance they enable, supporting the reuse of human demonstrations across embodiments.

Beyond contact adaptation, transferring human demonstrations at scale requires efficient generation of contact-dynamically feasible robot trajectories. Reinforcement learning (RL) can produce feedback policies that account for contact dynamics, but adapting these policies to new tasks or robot embodiments may require additional training~\cite{pmlr-v305-lum25a}. Deploying these policies on hardware may require further sim-to-real adaptation and validation to address discrepancies in contact dynamics and actuation between simulation and the real world~\cite{ibarz2021train}. These repeated requirements can limit scalability even when the underlying human demonstrations are reusable.
\begin{figure}
    \centering
    \includegraphics[width=\linewidth]{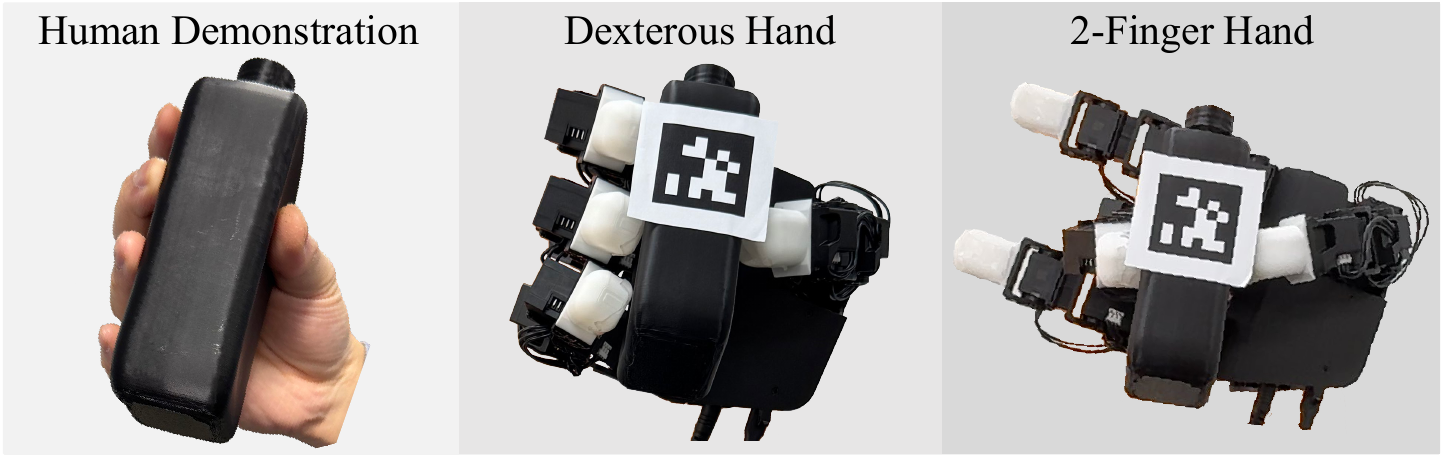}
    \caption{Morphology-aware manipulation transfer from a human demonstration to a dexterous hand and a two-finger configuration. Our framework adapts contact assignments to the available robot contact sites and uses gradient-based MPC to reproduce the demonstrated object motion in closed loop.}
    \label{fig1_pipeline}
\end{figure}

To address these challenges, we propose \Ours, a morphology-aware framework that enables cross-embodiment reuse of human demonstrations through a bilevel formulation. The outer level selects correspondences between demonstrated human contacts and robot contact sites based on the closed-loop task performance of an inner-level contact-implicit model predictive control (MPC), which optimizes robot controls through differentiable contact dynamics. This coupling adapts contact assignments to each embodiment while realizing the demonstrated object motion (Fig.~\ref{fig1_pipeline}). The same gradient-based MPC solver supports closed-loop execution in simulation and on physical hardware without task-specific policy training and sim-to-real adaptation. Across simulated manipulation tasks with diverse robot hands and grippers, \Ours generates executable trajectories approximately 85$\times$ faster than the RL-based retargeting and improves average success over the motion-retargeting baseline by 28.3 percentage points. Physical experiments further demonstrate closed-loop transfer to hardware, with higher success rates and faster trajectory generation than the existing motion-retargeting method. These results support scalable demonstration reuse across embodiments within a unified optimization framework. The main contributions of this work are summarized as follows:



\begin{itemize}
    \item We present \Ours, a bilevel framework for cross-embodiment manipulation transfer that selects human-to-robot contact correspondences based on closed-loop contact-implicit MPC performance. This integrates morphology adaptation with the feasibility of contact dynamics on the target robot system to execute the demonstrated manipulation.

    \item We formulate demonstration-guided contact-implicit MPC conditioned on the selected contact assignment, optimizing controls through differentiable contact dynamics. Contact modes and forces emerge within the prediction model, while state-feedback replanning corrects execution deviations. The formulation generates closed-loop controls from demonstrated object motion and contact interactions without an intermediate robot kinematic reference trajectory or task-specific policy training.

    \item We evaluate \Ours on 12 simulated manipulation tasks across a dexterous hand, reduced-finger configurations, and a parallel-jaw gripper. The results demonstrate cross-embodiment applicability through a shared contact-implicit MPC framework. Physical experiments validate closed-loop execution across hand configurations using the same controller, without additional policy adaptation or fine-tuning for hardware deployment.
\end{itemize}

\section{Related Work}


\subsection{Kinematic Motion Retargeting}
Kinematic motion retargeting maps human hand motion to robot joint configurations while accommodating differences in hand geometry and joint structure. Optimization-based methods typically formulate this mapping as an inverse kinematics (IK) problem, minimizing discrepancies in fingertip positions or other geometric features subject to joint limits, often with regularization for temporal smoothness~\cite{Qin-RSS-23, 10161311}. Learning-based methods instead learn this mapping from human hand poses or motion representations to robot configurations~\cite{shaw2024learning}.

However, geometric agreement alone does not ensure dynamically feasible manipulation. Differences in hand morphology and contact dynamics affect the resulting contact configuration, while actuation coupling and joint torque limits constrain the contact forces that the robot can generate~\cite{6579761}. A retargeted trajectory may therefore fail to maintain a stable grasp or produce the object wrench required for the demonstrated motion. These limitations motivate retargeting methods that account for contact interactions and the contact dynamics on the target systems.

\subsection{Contact- and Dynamics-Aware Retargeting}
Geometric contact-aware methods transfer demonstrated contact regions to the target hand~\cite{lakshmipathy2025kinematic}. To account for dynamics during execution, learning-based approaches use contact-aware motion references to guide RL or residual policy refinement~\cite{11696487,li2025maniptrans}. Morphometric Imitation combines morphology- and contact-aware retargeting with residual RL~\cite{sadjadpour2026morphometric}. Sampling-based approaches instead optimize controls by evaluating candidate sequences through physics simulation, avoiding separate policy training~\cite{11128433,pan2511spider}.

Scalable human dexterity transfer requires reusing demonstrations across tasks and robot embodiments while minimizing the computational and adaptation costs of generating executable controls. Differences in robot finger morphology and actuation complicate contact transfer, while fixed human-to-robot correspondences restrict alternative assignments that may achieve the same object motion~\cite{11455929}. RL-based approaches can adapt to embodiment-specific dynamics but may require additional training for new tasks or robots and further sim-to-real adaptation~\cite{ibarz2021train}. Sampling-based methods avoid policy training but incur repeated physics rollouts during control optimization.

\Ours enables cross-embodiment demonstration reuse through morphology-adaptive contact assignment and differentiable contact MPC, without task-specific policy training, candidate-control sampling, or sim-to-real adaptation.
\subsection{Contact-Implicit Model Predictive Control}


Contact-implicit MPC optimizes robot controls without prescribing contact modes, allowing contact interactions to emerge from the predicted dynamics~\cite{10614849}. Conventional approaches enforce contact constraints through complementarity formulations, resulting in constrained trajectory optimization problems~\cite{le2024contact}. Differentiable formulations employ smoothed contact dynamics or implicit differentiation to enable gradient-based optimization~\cite{pang2023global,10384795}. These developments have enabled online motion-contact planning using differential dynamic programming and tactile-feedback MPC for robust execution~\cite{jiang2026tactile}. Nevertheless, repeated contact resolution and differentiation remain computationally demanding for online optimization.

Complementarity-free contact models provide an explicit, differentiable contact response, avoiding complementarity solves during prediction~\cite{JinW-RSS-25}. Building on this formulation, we integrate demonstration-derived contact objectives into contact-implicit MPC and reuse local contact quantities throughout each optimization solve. This avoids repeated collision detection and constraint assembly, reducing the computational overhead of gradient-based optimization for closed-loop manipulation.
\section{Preliminaries: Complementarity-Free Contact-Implicit MPC}
Contact-rich manipulation involves intermittent interactions governed by unilateral contact constraints. Conventional contact models enforce these constraints through complementarity conditions, which lead to non-smooth, implicit contact dynamics and complicate its associated trajectory optimization~\cite{le2024contact,pang2023global}. To address this challenge, our framework adopts a complementarity-free contact model that approximates contact forces and non-smooth contact-mode transitions with a smooth, explicit formulation~\cite{JinW-RSS-25,borse2026comfree}. This section presents the differentiable complementarity-free contact dynamics and their integration into receding-horizon MPC.

\subsection{Complementarity-Free Contact Dynamics}
Consider a manipulation system with configuration $\mathbf q\in\mathcal Q$, velocity $\mathbf v\in\mathbb R^{n_v}$, control input $\mathbf u\in\mathbb R^{n_u}$, and state $\mathbf x=(\mathbf q,\mathbf v)$. Over a time step $\Delta t>0$, the dynamics satisfy
\begin{equation}
    \mathbf M(\mathbf q)(\mathbf v^{+}-\mathbf v)
    =
    \mathbf f_{\mathrm{sm}}(\mathbf x,\mathbf u)\Delta t
    +\mathbf J^\top\boldsymbol\lambda\Delta t,
    \label{eq:contact_dynamics}
\end{equation}
where $\mathbf v^{+}$ is the next-step velocity, $\mathbf M$ is the generalized mass matrix, $\mathbf f_{\mathrm{sm}}$ collects all non-contact generalized forces, and $\mathbf J^\top\boldsymbol\lambda$ is the step-averaged generalized contact force. The velocity prediction under non-contact forces is
\begin{equation}
    \mathbf v_{\mathrm{smooth}}^{+}
    :=
    \mathbf v+\mathbf M^{-1}(\mathbf q)
    \mathbf f_{\mathrm{sm}}(\mathbf x,\mathbf u)\Delta t.
    \label{eq:smooth_dynamics}
\end{equation}

We consider normal contact and tangential friction. For each contact, let $\mathbf J^n$ denote the relative normal-velocity Jacobian, positive at separation, and $\mathbf J_i^f$ the tangential-velocity Jacobian along direction $i$, with friction coefficient $\mu_i$. The polyhedral dual-cone constraints are
\begin{equation}
    \mathbf J\mathbf v^{+}
    +\boldsymbol\psi/\Delta t
    \geq \mathbf 0,
    \label{eq:dual_cone_constraints}
\end{equation}
where $\mathbf J\in\mathbb R^{N\times n_v}$ stacks $\mathbf J^n\pm\mu_i\mathbf J_i^f$ over all candidate contacts. For row $r=1,\ldots,N$, $\mathbf J_r$ denotes its Jacobian and $\psi_r$ its signed contact distance minus the inclusion margin, shared across rows of the same contact.


Following the complementarity-free prediction-correction formulation, we compute the contact coefficients using a smoothed impedance response:
\begin{equation}
    \boldsymbol\lambda
    =
    \sigma_\beta\!\left(
    -\mathbf K(\mathbf q)
        \left(\mathbf J\mathbf v_{\mathrm{smooth}}^{+}
              \Delta t+\boldsymbol\psi\right)
    -\mathbf D(\mathbf q)
        \mathbf J\mathbf v_{\mathrm{smooth}}^{+}
    \right),
    \label{eq:softplus_contact}
\end{equation}
where $\sigma_\beta(z)=\beta^{-1}\log(1+\exp(\beta z))$ acts elementwise, and $\beta>0$ controls the smoothing sharpness. The predicted residual $\mathbf J\mathbf v_{\mathrm{smooth}}^{+}\Delta t +\boldsymbol\psi$ measures violation of the dual-cone constraints, while the diagonal matrices $\mathbf K$ and $\mathbf D$ specify stiffness and damping.

The resulting velocity correction is
\begin{equation}
    \mathbf v^{+}
    =
    \mathbf v_{\mathrm{smooth}}^{+}
    +\mathbf M^{-1}(\mathbf q)
    \mathbf J^\top\boldsymbol\lambda\Delta t.
    \label{eq:contact_velocity_correction}
\end{equation}
We compute the coefficients independently, and their nonnegativity ensures that the resulting contact forces lie within the specified friction pyramid.

The impedance gains are motivated by the contact-space inertia relation
\begin{equation}
    \mathbf K(\mathbf q)\Delta t+\mathbf D(\mathbf q)
    \approx
    \frac{1}{\Delta t}
    \left(
    \mathbf J\mathbf M^{-1}(\mathbf q)\mathbf J^\top
    \right)^{-1},
    \label{eq:dual_cone_impedance}
\end{equation}
with a diagonal or regularized approximation used for redundant constraint rows. In our implementation, the diagonal entries are parameterized as $K_r=\widehat m_r k_{\mathrm{CF}}/\Delta t$ and $D_r=\widehat m_r d_{\mathrm{CF}}/\Delta t$, where $\widehat m_r>0$ is an impedance-scaled mass coefficient, $k_{\mathrm{CF}}$ is position-correction gain, and $d_{\mathrm{CF}}$ is damping gain.

Finally, semi-implicit Euler integration gives
\begin{equation}
    \mathbf q^{+}
    =
    \mathbf q\oplus\Delta t\,\mathbf v^{+},
    \qquad
    \mathbf x^{+}
    =
    f_{\mathrm{CF}}(\mathbf x,\mathbf u),
    \label{eq:cf_dynamics}
\end{equation}
where $\oplus$ denotes configuration integration, including quaternion integration for rotational coordinates. The smoothed model supports differentiation through multi-step rollouts under the local contact approximation in Section~\ref{sec:contact_mpc}.

\subsection{Receding-Horizon Contact-Implicit MPC}
We formulate the differentiable contact dynamics into a receding-horizon MPC framework. At control step $k$, given the current state $\mathbf x_k$, we optimize a control sequence over a horizon of $H$ steps:
\begin{equation}
    \mathbf U_k
    =
    \begin{bmatrix}
        \mathbf u_{0|k}^{\top}
        &
        \cdots
        &
        \mathbf u_{H-1|k}^{\top}
    \end{bmatrix}^{\top}
    \in\mathbb R^{Hn_u}.
    \label{eq:control_sequence}
\end{equation}
Starting from the current state $\mathbf x_{0|k}=\mathbf x_k$, we solve the finite-horizon optimization
\begin{equation}
\begin{aligned}
    \mathbf U_k^{*}
    =
    &\arg\min_{\mathbf U_k} J_k(\mathbf U_k)\\
    \mathrm{s.t.}\quad
    \mathbf x_{\tau+1|k}
    &=
    f_{\mathrm{CF}}
    (\mathbf x_{\tau|k},\mathbf u_{\tau|k}),
\end{aligned}
\label{eq:prelim_mpc}
\end{equation}
where the dynamics constraints apply for $\tau=0,\ldots,H-1$, and $J_k$ is the finite-horizon objective defined in the following.

The objective gradient $\nabla_{\mathbf U_k}J_k$ is obtained by differentiating through the dynamics rollout and guides iterative updates to the control sequence. We apply $\mathbf u_k=\mathbf u_{0|k}^{*}$ and replan with updated state and contact information.
\section{Problem Formulation}
Given a human demonstration $\mathcal D$ and a target robot embodiment $\mathcal R$, the objective is to generate executable robot controls that track the demonstrated object motion while adapting the contact configuration to the robot's morphology. This involves two coupled decisions: assigning demonstrated human contact roles to robot contact sites and optimizing controls under the selected assignment. We formulate these decisions as a bilevel optimization problem, where the outer level determines the contact assignment and the inner level optimizes robot controls using contact-implicit MPC with complementarity-free contact dynamics.

\subsection{Morphology-Adaptive Cross-Embodiment Transfer}

Let $\mathcal I^h=\{1,\ldots,N_h\}$ index the human fingertips represented in the demonstration, and let $\mathcal A^r(\mathcal R)=\{a_1,\ldots,a_{N_r}\}$ denote the candidate contact sites of the target robot. Other surfaces, such as the palm, are excluded from contact assignment, although they may contact the object during execution. A contact assignment maps a subset of human fingertips to robot contact sites:
\begin{equation}
    \pi:
    \mathcal I_{\pi}^{h}
    \rightarrow
    \mathcal A^r(\mathcal R),
    \qquad
    \mathcal I_{\pi}^{h}\subseteq\mathcal I^h,
    \label{eq:contact_assignment}
\end{equation}
where $\mathcal I_{\pi}^{h}$ contains the selected fingertip indices. Selecting a subset accommodates robots with fewer candidate contact sites than demonstrated fingertips.

For each embodiment, the admissible candidate assignments form a finite set
\begin{equation}
    \Pi(\mathcal R)
    =
    \{\pi_1,\ldots,\pi_{N_\pi}\}.
    \label{eq:assignment_set}
\end{equation}
The target robot's morphology constrains these assignments.
Each candidate determines how the selected fingertip trajectories and contact cues define the interaction objectives of the inner-level contact-implicit MPC problem.

\subsection{Task-Driven Cross-Embodiment Control Formulation}
Given a contact assignment $\pi\in\Pi(\mathcal R)$, the demonstration $\mathcal D$ defines the MPC objective $J_k(\mathbf U_k;\mathcal D,\pi)$. Executing receding-horizon MPC over $K$ control steps yields the closed-loop state trajectory and corresponding applied control sequence:
\begin{equation}
    \mathbf X^{\mathrm{cl}}(\pi)
    = \{\mathbf x_k(\pi)\}_{k=0}^{K},\quad
    \mathbf U^{\mathrm{cl}}(\pi)
    = \{\mathbf u_k^\star(\pi)\}_{k=0}^{K-1},
    \label{eq:closed_loop_rollout}
\end{equation}
where $\mathbf u_k^\star(\pi)$ is the first input of $\mathbf U_k^\star(\pi)$.

Let $S(\pi)$ denote the task-level cost of the resulting closed-loop behavior. Morphology-aware transfer is formulated as
\begin{equation}
\begin{aligned}
    \pi^\star
    &= \arg\min_{\pi\in\Pi(\mathcal R)} S(\pi)\\
    \mathrm{s.t.}\quad
    \mathbf U_k^\star(\pi)
    &= \arg\min_{\mathbf U_k}
    J_k(\mathbf U_k;\mathcal D,\pi),
\end{aligned}
    \label{eq:bilevel_formulation}
\end{equation}
where each inner problem satisfies the dynamics constraints in~\eqref{eq:prelim_mpc} and is initialized at $\mathbf x_k(\pi)$, for $k=0,\ldots,K-1$. The outer level therefore selects the contact assignment based on the closed-loop behavior generated by the inner-level contact-implicit MPC.
\section{Demonstration-Driven Cross-Embodiment Control Framework}\label{framework}
\begin{figure}
    \centering
    \includegraphics[width=0.95\linewidth]{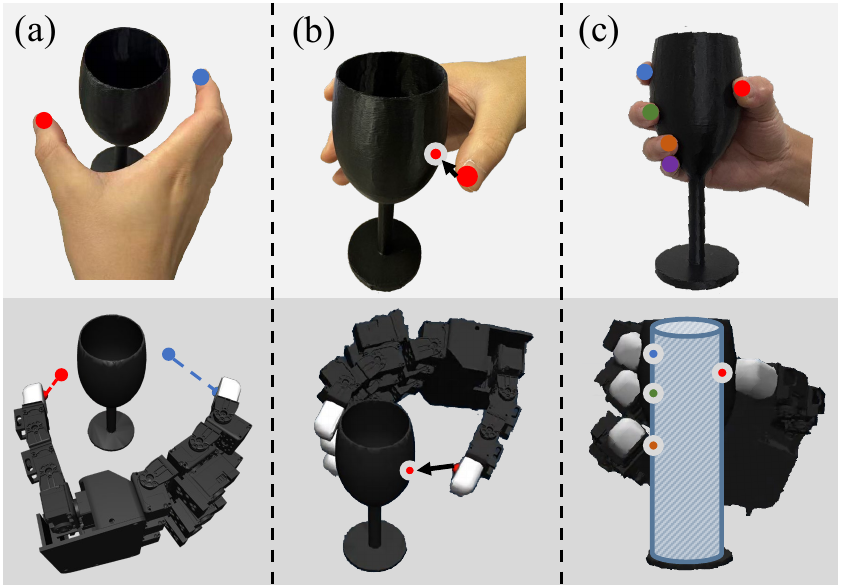}
    \caption{Human demonstrations (top) and corresponding robot-side targets (bottom). (a) Fingertip correspondence across embodiments. (b) Projection of near-contact fingertip positions onto the object surface to construct tracking targets. (c) Surface-proximity targets defined using a primitive approximation of the object geometry. Colors indicate fingertip correspondences.}
    \label{human_demo}
\end{figure}
This section describes the implementation of the bilevel formulation introduced in the previous section. We first derive task and contact objectives from the human demonstration, then construct morphology-dependent contact assignments, and finally optimize and execute robot controls using differentiable contact-implicit MPC.

\subsection{Demonstration Representation and Control Objectives}\label{demonstration}
A human demonstration of length $K$ is represented as
\begin{equation}
    \mathcal D
    =
    \left\{
    \bar{\mathbf T}^o_k,
    \bar{\mathbf p}^h_k,
    \mathcal M^o
    \right\}_{k=0}^{K-1},
    \label{eq:demo_representation}
\end{equation}
where $\bar{\mathbf T}^{o}_k=(\bar{\mathbf R}^{o}_k,\bar{\mathbf t}^{o}_k)\in SE(3)$ denotes the demonstrated object pose. The collection $\bar{\mathbf p}^{h}_k=\{\bar{\mathbf p}^{h}_{k,i}\}_{i=1}^{N_h}$ contains the human fingertip positions, extracted from the MANO hand mesh~\cite{MANO:SIGGRAPHASIA:2017} using predefined vertex indices for the fingertips. Here, $\bar{\mathbf p}^{h}_{k,i}\in\mathbb R^3$ denotes the position of human fingertip $i$ at frame $k$. The mesh $\mathcal M^o$ describes the object geometry and is shared across all frames.

For a given contact assignment $\pi$, the demonstration quantities specify robot-side targets, illustrated in Fig.~\ref{human_demo}, which define the following control objectives.

\subsubsection{Object tracking objective}
The demonstration is resampled to the control time grid, so that prediction step $\tau$ at control step $k$ corresponds to demonstration frame $k+\tau$.
The object tracking objective penalizes the deviation between the predicted object pose
$\mathbf T^o_{\tau|k}=(\mathbf R^o_{\tau|k},\mathbf t^o_{\tau|k})$
and the corresponding demonstrated pose:
\begin{equation}
\begin{aligned}
    J^{\mathrm{obj}}_k(\mathbf U_k)
    \!\!=\!\!\!
    \sum_{\tau=0}^{H-1}\!\!
    \Big[\!
        &
        \left\|
        \mathbf t^o_{\tau|k}
        \!-
        \bar{\mathbf t}^{o}_{k\!+\!\tau}
        \right\|_2^2
        \!\!+\!
        \left(
        \!1\!-\!
        \left|
        (\mathbf q^o_{\tau|k})\!^\top
        \bar{\mathbf q}^{o}_{k\!+\!\tau}
        \right|
        \right)\!\!
    \Big],
    \label{eq:J_obj}
\end{aligned}
\end{equation}
where $\mathbf q^o_{\tau|k}$ and $\bar{\mathbf q}^{o}_{k+\tau}$ are unit quaternions representing the predicted and demonstrated object orientations, respectively. The absolute inner product makes the orientation error invariant to quaternion sign.

\subsubsection{Fingertip tracking objective}
Given a contact assignment $\pi$, each selected human fingertip $i\in\mathcal I_\pi^h$ corresponds to robot contact site $\pi(i)$. The demonstrated human fingertip position is first expressed in the
object frame:
\begin{equation}
    \bar{\mathbf r}^{h}_{k,i}
    =
    (\bar{\mathbf R}^{o}_k)^\top
    \left(
    \bar{\mathbf p}^{h}_{k,i}
    -
    \bar{\mathbf t}^{o}_k
    \right).
    \label{fpobj}
\end{equation}

Let $\partial\mathcal M^o$ denote the object's triangle-mesh surface in the object frame. The surface projection operator returns a nearest point:
\begin{equation}
    \operatorname{Proj}_{\partial\mathcal M^o}(\mathbf r)
    \in
    \arg\min_{\mathbf y\in\partial\mathcal M^o}
    \|\mathbf r-\mathbf y\|_2^2.
    \label{eq:mesh_projection}
\end{equation}
Demonstrated fingertip positions within a distance $d_{\mathrm{proj}}$ of the surface $\partial\mathcal M^o$ are projected onto it, while the remaining positions are retained:
\begin{equation}
    \widetilde{\mathbf r}^{h}_{k,i}
    =
    \begin{cases}
        \operatorname{Proj}_{\partial\mathcal M^o}
        (\bar{\mathbf r}^{h}_{k,i}),
        & d^h_{k,i}\leq d_{\mathrm{proj}},\\
        \bar{\mathbf r}^{h}_{k,i},
        & \text{otherwise},
    \end{cases}
    \label{eq:projected_fingertip_target}
\end{equation}
where $d^h_{k,i}$ is the unsigned distance from $\bar{\mathbf r}^{h}_{k,i}$ to $\partial\mathcal M^o$ and $d_{\mathrm{proj}}\geq 0$ is the projection threshold, as illustrated in Fig.~\ref{human_demo}(a) and (b).

At prediction step $\tau$ of the MPC problem solved at time $k$, the reference at demonstration frame $k+\tau$ is transformed into the world frame using the predicted object pose:
\begin{equation}
    \widehat{\mathbf p}^{h}_{\tau|k,i}
    =
    \mathbf t^o_{\tau|k}
    +
    \mathbf R^o_{\tau|k}
    \widetilde{\mathbf r}^{h}_{k+\tau,i}.
\end{equation}
This construction preserves the processed fingertip reference relative to the object while allowing the world-frame target to follow deviations from the demonstrated object trajectory.

Let $\mathbf p^r_{\tau|k,\pi(i)}$ denote the assigned robot contact site's position, computed by forward kinematics from the predicted robot configuration. The fingertip tracking objective aligns this position with the corresponding target. The tracking error is
\begin{equation}
    e^{c}_{\tau|k,i}
    =
    \left\|
    \mathbf p^r_{\tau|k,\pi(i)}
    -
    \widehat{\mathbf p}^{h}_{\tau|k,i}
    \right\|_2.
    \label{eq:contact_error}
\end{equation}

The fingertip tracking objective penalizes deviations of the assigned robot contact sites from their corresponding targets:
\begin{equation}
    J^{\mathrm{con}}_k(\mathbf U_k;\pi)
    =
    \sum_{\tau=0}^{H-1}
    \sum_{i\in\mathcal I_\pi^h}
    \rho_{\delta_{\mathrm H}}
    \left(
    e_{\tau|k,i}
    \right),
    \label{eq:J_contact}
\end{equation}
where $e_{\tau|k,i}$ depends on $\mathbf U_k$ through the predicted robot and object states. The Huber penalty is
\begin{equation}
    \rho_{\delta_{\mathrm H}}(e)
    =
    \begin{cases}
        \frac{1}{2}e^2,
        & 0\leq e\leq\delta_{\mathrm H},\\[1mm]
        \delta_{\mathrm H}
        \left(
        e-\frac{1}{2}\delta_{\mathrm H}
        \right),
        & e>\delta_{\mathrm H},
    \end{cases}
    \label{eq:huber_contact}
\end{equation}
where $\delta_{\mathrm H}>0$ sets the transition from quadratic to linear penalization, limiting the influence of large tracking errors.

\subsubsection{SDF contact objective}
The fingertip tracking objective aligns assigned robot contact sites with demonstration-derived targets, while a complementary signed distance field (SDF) objective encourages proximity to the object surface during demonstrated contact. To evaluate this objective, we approximate the object mesh $\mathcal M^o$ with a geometric primitive $\widetilde{\mathcal M}^o$, such as a cylinder or box, defined in the object frame (Fig.~\ref{human_demo}(c)). The primitive's analytical SDF enables efficient distance evaluation without repeated queries against the full object mesh. 

The SDF of the primitive geometry is
\begin{equation}
    \phi_{\widetilde{\mathcal M}^o}(\mathbf r)
    =
    \begin{cases}
        \displaystyle
        \min_{\mathbf y\in\partial\widetilde{\mathcal M}^o}
        \|\mathbf r-\mathbf y\|_2,
        & \mathbf r\notin\widetilde{\mathcal M}^o,\\[3mm]
        \displaystyle
        -\min_{\mathbf y\in\partial\widetilde{\mathcal M}^o}
        \|\mathbf r-\mathbf y\|_2,
        & \mathbf r\in\widetilde{\mathcal M}^o.
    \end{cases}
    \label{eq:sdf_definition}
\end{equation}
Positive values indicate separation from the primitive, negative values indicate penetration, and zero corresponds to its surface.

As in~\eqref{fpobj}, the predicted position of the robot contact site $\pi(i)$ is transformed into the object frame using the predicted object pose:
\begin{equation}
    \mathbf r^r_{\tau|k,i}(\pi)
    =
    (\mathbf R^o_{\tau|k})^\top
    \left(
    \mathbf p^r_{\tau|k,\pi(i)}
    -
    \mathbf t^o_{\tau|k}
    \right).
    \label{eq:robot_contact_object_frame}
\end{equation}
The corresponding signed distance is
\begin{equation}
    \phi^r_{\tau|k,i}(\pi)
    =
    \phi_{\widetilde{\mathcal M}^o}
    \left(
    \mathbf r^r_{\tau|k,i}(\pi)
    \right).
    \label{eq:robot_contact_sdf}
\end{equation}

To identify contact phases in the human demonstration, we infer a binary contact indicator for each human fingertip from its proximity to the object:
\begin{equation}
    c^h_{k,i}
    =
    \begin{cases}
        1, & d^h_{k,i}<d_{\mathrm{th}},\\
        0, & \text{otherwise},
    \end{cases}
    \label{eq:demo_contact_gate}
\end{equation}
where $d^h_{k,i}$ is the minimum unsigned distance from human fingertip $i$ to the original object mesh at demonstration frame $k$, and $d_{\mathrm{th}}>0$ is the contact threshold.

Using the SoftPlus function defined in~\eqref{eq:softplus_contact}, the surface-band penalty is
\begin{equation}
    B_{\epsilon}(\phi)
    =
    \sigma_{\beta_{\mathrm{SDF}}}
    \left(|\phi|-\epsilon\right),
    \label{eq:sdf_band}
\end{equation}
where $\epsilon\geq 0$ is the band half-width and $\beta_{\mathrm{SDF}}>0$ controls the approximation sharpness. This function approximates $\max(0,|\phi|-\epsilon)$, penalizing deviations outside the band $|\phi|\leq\epsilon$.

The resulting SDF contact objective is
\begin{equation}
    J^{\mathrm{SDF}}_k(\mathbf U_k;\pi)
    =
    \sum_{\tau=0}^{H-1}
    \sum_{i\in\mathcal I_\pi^h}
    c^h_{k+\tau,i}
    B_{\epsilon}
    \left(
    \phi^r_{\tau|k,i}(\pi)
    \right).
    \label{eq:J_sdf}
\end{equation}
This term encourages contact with the object by penalizing separation and penetration beyond a narrow surface band during demonstrated contact phases. In implementation, the primitive dimensions are slightly reduced to place the target surface just inside the object mesh, biasing the assigned robot sites toward contact and reducing residual separation.

\subsubsection{Control regularization}
We penalize control magnitude and changes between consecutive inputs:
\begin{equation}
    J^{\mathrm{ctrl}}_k(\mathbf U_k)=
    \sum_{\tau=0}^{H-1}
    \|\mathbf u_{\tau|k}\|_2^2+
    \sum_{\tau=0}^{H-1}
    \|\mathbf u_{\tau|k}-\mathbf u_{\tau-1|k}\|_2^2,
\label{eq:control_regularization}
\end{equation}
where $\mathbf u_{-1|k}$ is the input applied at the previous control step.

\subsubsection{Terminal objective}

A terminal objective further encourages progress toward the end of the prediction horizon:
\begin{equation}
    J^{\mathrm{term}}_k(\mathbf U_k)
    \!=\!
    \left\|
    \mathbf t^o_{H|k}
    -
    \bar{\mathbf t}^{o}_{k+H}
    \right\|_2^2
    \!+\!
    \left(
    1\!-\!
    \left|
    (\mathbf q^o_{H|k})^\top
    \bar{\mathbf q}^{o}_{k+H}
    \right|
    \right).
    \label{eq:J_terminal}
\end{equation}

The complete finite-horizon objective combines object tracking, contact guidance, control regularization, and terminal tracking:
\begin{equation}
\begin{aligned}
    J_k(\mathbf U_k;\mathcal D,\pi)
    ={}&
    J^{\mathrm{obj}}_k(\mathbf U_k)
    + J^{\mathrm{con}}_k(\mathbf U_k;\pi)\\
    + J^{\mathrm{SDF}}_k&(\mathbf U_k;\pi)
    + J^{\mathrm{ctrl}}_k(\mathbf U_k)
    + J^{\mathrm{term}}_k(\mathbf U_k).
\end{aligned}
    \label{eq:complete_mpc_objective}
\end{equation}
Dependence on the demonstration $\mathcal D$ and the weighting coefficients is omitted from the individual terms for brevity. The first three terms track the demonstrated object motion and guide the assigned robot contact sites. The remaining terms regularize control inputs and penalize the terminal object-pose error.
\begin{figure*}
    \centering
    \includegraphics[width=0.95\linewidth]{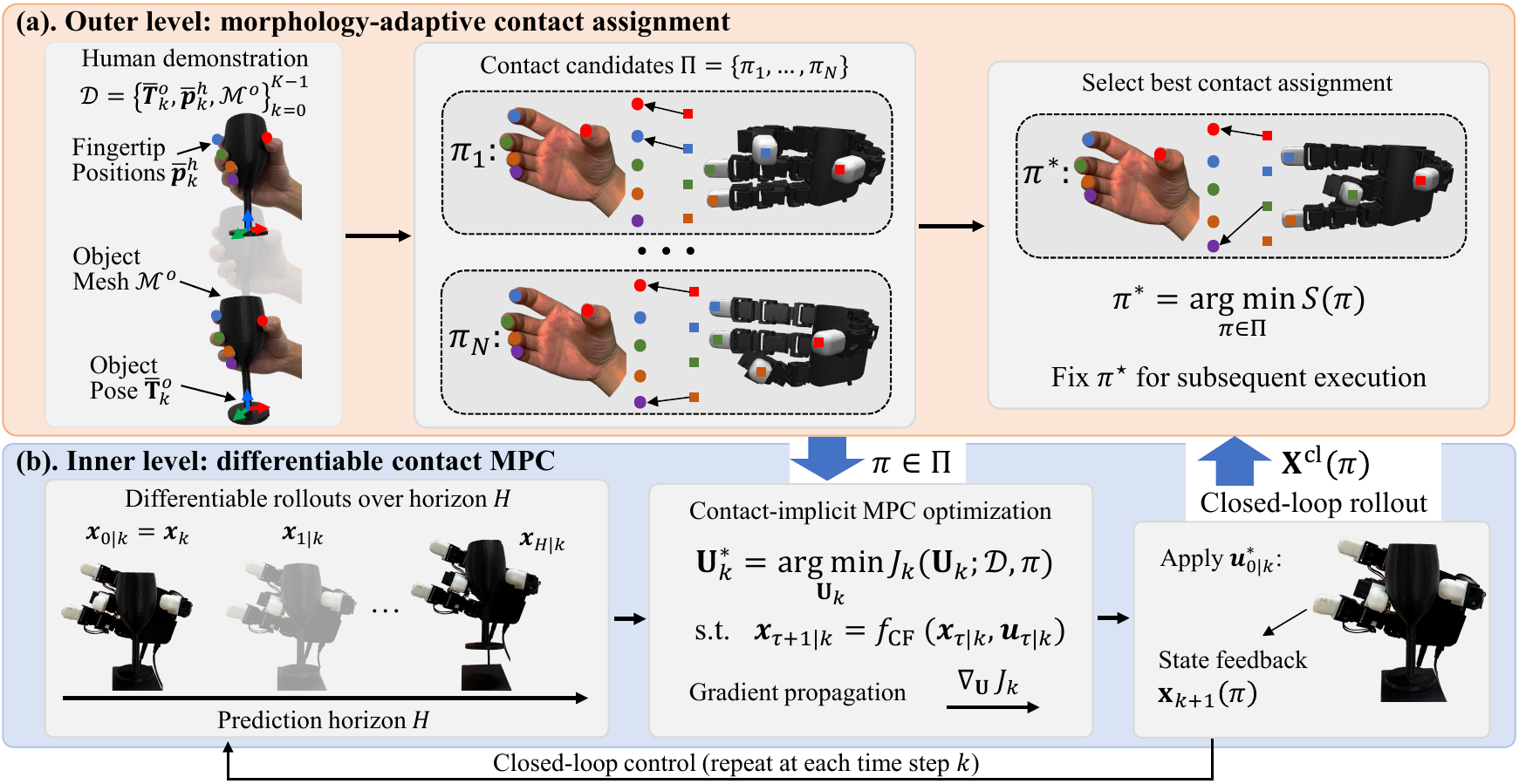}
    \caption{Overview of the bilevel manipulation transfer framework. (a) The outer level selects a morphology-adaptive contact assignment by evaluating object tracking and contact maintenance over the closed-loop rollout of each candidate. (b) For each assignment, the inner level optimizes controls through differentiable contact dynamics, applies the first optimized input, and replans using state feedback. The selected assignment $\pi^\star$ remains fixed during subsequent execution.}
    \label{fig:bilevel}
\end{figure*}

\subsection{Bilevel Contact Assignment and Control}\label{bilevel}

We solve the bilevel problem in~\eqref{eq:bilevel_formulation} by evaluating candidate contact assignments through closed-loop contact-implicit MPC rollouts, as illustrated in Fig.~\ref{fig:bilevel}(a). The outer level selects an assignment based on the manipulation behavior generated by the inner-level controller.

For a robot with $N_r$ available contact sites, we construct $\Pi(\mathcal R)$ by selecting human fingertip subsets and forming one-to-one mappings to robot contact sites under the morphological constraints of $\mathcal R$. When $N_r<N_h$, candidates differ in both the selected human fingertips and their assignment to robot sites.

We initialize the robot configuration from the first demonstration frame using a kinematic retargeting method adapted from AnyTeleop~\cite{Qin-RSS-23}. The initialization minimizes fingertip position errors under joint limits, with regularization toward a nominal configuration. We use the prescribed contact correspondences only for initialization and adapt them through the outer-level contact assignment. Contact-implicit MPC computes subsequent controls without a retargeted robot kinematic reference trajectory.

Each candidate $\pi$ determines the robot sites used in the fingertip tracking and SDF objectives. We evaluate each candidate from the same initial state under identical contact-implicit MPC settings, solving the inner control problem and applying the first optimized input at each control step to obtain $\mathbf X^{\mathrm{cl}}(\pi)$, as defined in~\eqref{eq:closed_loop_rollout}. The outer-level cost evaluates this closed-loop trajectory:
\begin{equation}
\begin{aligned}
    S(\pi)
    &\equiv
    S\bigl(\mathbf X^{\mathrm{cl}}(\pi);\mathcal D,\pi\bigr)\\
    &=
    S_{\mathrm{obj}}(\pi)
    +
    S_{\mathrm{con}}(\pi),
\end{aligned}
    \label{eq:assignment_score}
\end{equation}
where dependence on the trajectory and demonstration is omitted from the component scores for brevity.

The object-tracking score is averaged over the rollout:
\begin{equation}
\begin{aligned}
    S_{\mathrm{obj}}(\pi)
    =
    \frac{1}{K}
    \sum_{k=0}^{K-1}
    \Big[
        &\left\|
        \mathbf t_k^o(\pi)
        -
        \bar{\mathbf t}_k^o
        \right\|_2^2\\
        &+
        \left(
        1-
        \left|
        \mathbf q_k^o(\pi)^\top
        \bar{\mathbf q}_k^o
        \right|
        \right)
    \Big],
    \label{eq:assignment_object_score}
\end{aligned}
\end{equation}
where $\mathbf t_k^o(\pi)$ and $\mathbf q_k^o(\pi)$ denote the object position and unit quaternion at the executed
state $\mathbf x_k(\pi)$.

We assess contact maintenance through the proximity of assigned robot sites to the object surface:
\begin{equation}
    c^r_{k,i}(\pi)
    =
    \sigma\left(
    \kappa\left(
    d_{\mathrm{th}}
    -
    |\phi^r_{k,i}(\pi)|
    \right)
    \right),
    \label{eq:robot_contact_indicator}
\end{equation}
where $\sigma(z)=1/(1+\exp(-z))$, $\kappa>0$ controls the transition sharpness, and $\phi^r_{k,i}(\pi)$ is the signed distance of robot site $\pi(i)$ evaluated at $\mathbf x_k(\pi)$. The contact-maintenance score is
\begin{equation}
    S_{\mathrm{con}}(\pi)
    =
    \frac{1}{K|\mathcal I_\pi^h|}
    \sum_{k=0}^{K-1}
    \sum_{i\in\mathcal I_\pi^h}
    c^h_{k,i}
    \left(1-c^r_{k,i}(\pi)\right).
    \label{eq:assignment_contact_score}
\end{equation}
The human demonstration contact indicator $c^h_{k,i}$ activates this penalty only during demonstrated contact, penalizing assigned robot sites that lie away from the surface.

We solve the discrete outer problem in~\eqref{eq:bilevel_formulation} by evaluating all candidates in $\Pi(\mathcal R)$ and selecting the assignment with the best score. The selected assignment $\pi^\star$ remains fixed during subsequent execution, while contact-implicit MPC updates the controls using state feedback.

\subsection{Differentiable Contact MPC and Closed-Loop Control}\label{sec:contact_mpc}
As illustrated in Fig.~\ref{fig:bilevel}(b), the inner level optimizes a control sequence for a fixed assignment $\pi$ using differentiable contact dynamics. The resulting contact-implicit MPC controller evaluates candidate assignments at the outer level and executes the selected assignment $\pi^\star$.

Updating contact geometry throughout predicted rollouts requires repeated collision detection and assembly of contact Jacobians and Delassus matrices~\cite{le2024contact}, increasing computational cost~\cite{10384795}. Changes in contact sets or geometric features can also introduce nonsmoothness that complicates differentiation~\cite{10160251}. To reduce this overhead, a local contact model is constructed once per control step and reused throughout the MPC optimization~\cite{JinW-RSS-25}.

\begin{algorithm}[t]
\caption{Closed-Loop Differentiable Contact MPC}
\label{alg:closed_loop_mpc}
\begin{algorithmic}[1]
\REQUIRE $\mathcal D$, $\pi$, $H$, $K$,
$\mathbf U_{\mathrm{init}}$, $N_{\max}$,
evaluation interval $B$
\ENSURE $\mathbf X^{\mathrm{cl}}(\pi)$,
$\mathbf U^{\mathrm{cl}}(\pi)$
\FOR{$k=0,\ldots,K-1$}
    \STATE Observe $\mathbf x_k$; assemble and freeze $\mathcal C_k$
    \STATE Initialize $\mathbf U$ with $\mathbf U_{\mathrm{init}}$ if $k=0$, otherwise with $\operatorname{Shift}(\mathbf U_{k-1}^{\star})$
    \STATE $\mathbf U_k^\star\leftarrow\mathbf U$;
    reset Adam and stopping statistics; $\ell\leftarrow0$
    \WHILE{$\ell<N_{\max}$}
        \FOR{$j=1,\ldots,\min(B,N_{\max}-\ell)$}
            \STATE Compute $\beta_\ell$
            using~\eqref{eq:contact_annealing}
            \STATE $\mathbf g\leftarrow
            \operatorname{Clip}\!\left(
            \nabla_{\mathbf U}J_k(\mathbf U;\beta_\ell)
            \right)$         
            \STATE $\mathbf U\leftarrow
            \mathcal P_{\mathcal U^H}
            \bigl(\operatorname{AdamStep}
            (\mathbf U,\mathbf g)\bigr)$;
            $\ell\leftarrow\ell+1$
        \ENDFOR
        \IF{$J_k(\mathbf U;\beta_{\mathrm{final}})
            \geq J_k(\mathbf U_k^\star;\beta_{\mathrm{final}})$}
            \STATE \textbf{break}
        \ENDIF
        \STATE Update stopping statistics;
        $\mathbf U_k^\star\leftarrow\mathbf U$
        \IF{early-stopping criteria are met}
            \STATE \textbf{break}
        \ENDIF
    \ENDWHILE
    \STATE Apply $\mathbf u_k\leftarrow\mathbf u_{0|k}^{\star}$
\ENDFOR
\STATE Observe $\mathbf x_K$
\RETURN $\mathbf X^{\mathrm{cl}}(\pi)$,
$\mathbf U^{\mathrm{cl}}(\pi)$
\end{algorithmic}
\end{algorithm}

At control step $k$, collision detection, constraint assembly and contact parameter evaluation at $\mathbf x_k$ yield
\begin{equation}
    \mathcal C_k
    =
    \left\{
    \mathbf J_{k,r},
    \psi_{k,r},
    \widehat m_{k,r}
    \right\}_{r=1}^{N_k},
    \label{eq:frozen_contact_quantities}
\end{equation}
where $N_k$ is the number of assembled constraint rows. The quantities follow the definitions in the contact model. The candidate contact set, row Jacobians, position residuals, and mass coefficients remain fixed throughout the prediction horizon and across all optimization iterations within the current MPC solve. With these quantities fixed, we rewrite the predicted dynamics in~\eqref{eq:cf_dynamics} as $\mathbf x_{\tau+1|k}=f_{\mathrm{CF}}(\mathbf x_{\tau|k},\mathbf u_{\tau|k};\mathcal C_k)$ for $\tau=0,\ldots,H-1$, with initial condition $\mathbf x_{0|k}=\mathbf x_k$.

Reusing $\mathcal C_k$ limits collision detection and constraint assembly to once per contact-implicit MPC solve and excludes their derivatives from the control-gradient computation. The system mass matrix and smooth forces are updated from the predicted state, whereas the contact model uses the fixed row Jacobians and position residuals together with the predicted velocities to recompute contact-force coefficients at each step. Thus, contact forces retain sensitivity to the control inputs, although the rollout does not update contact geometry or discover new candidate contacts within the solve. The local contact model is refreshed at the next control step.

At the first control step, the optimization is initialized with $\mathbf U_{\mathrm{init}}=\mathbf 0\in\mathbb R^{Hn_u}$. At subsequent steps, the previous solution is shifted forward and its final input repeated to warm-start the optimization. Gradients $\nabla_{\mathbf U_k}J_k$ are computed by automatic differentiation through the rollout. Controls are updated using Adam~\cite{kingma2015adam} with a decaying learning rate, global-norm gradient clipping, and projection onto the admissible control range.
\begin{figure}
    \centering
    \includegraphics[width=0.9\linewidth]{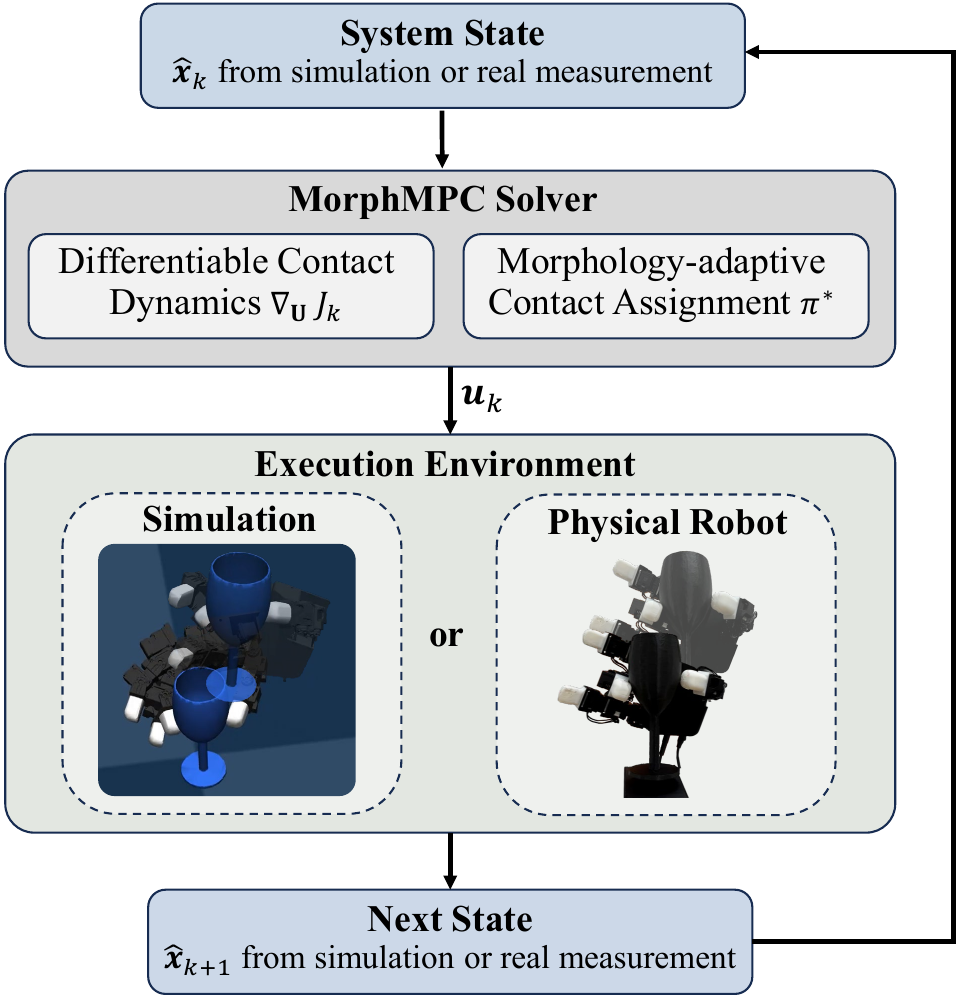}
    \caption{Shared contact-implicit MPC solver for simulation and physical execution. The solver computes controls from the latest system state using differentiable contact dynamics and the selected contact assignment. The execution environment applies the control and supplies state feedback.}
    \label{solver}
\end{figure}

During optimization, the SoftPlus parameter $\beta$ in~\eqref{eq:softplus_contact} is set to $\beta_l$ at iteration $l$, following the linear schedule
\begin{equation}
    \beta_l
    =
    \beta_{\mathrm{init}}
    +
    \frac{l}{N_{\max}-1}
    \left(
    \beta_{\mathrm{final}}-\beta_{\mathrm{init}}
    \right),
    \label{eq:contact_annealing}
\end{equation}
where $l=0,\ldots,N_{\max}-1$, $N_{\max}>1$ is the maximum number of optimization iterations, and $\beta_{\mathrm{final}}>\beta_{\mathrm{init}}>0$. This continuation gradually sharpens the smooth approximation to the positive-part force law. The schedule restarts from $\beta_{\mathrm{init}}$ at each control step.

We optimize in fixed-size batches. To compare successive solutions consistently during annealing, each batch is evaluated at $\beta_{\mathrm{final}}$. Updates that fail to reduce this cost are rejected, and optimization terminates. After a minimum iteration budget, we also stop when either the relative cost improvement or the change in the first control input remains below its threshold for consecutive batches, avoiding further computation once progress or the executed action has stabilized.

Algorithm~\ref{alg:closed_loop_mpc} summarizes the optimization and execution loop. For brevity, $J_k(\mathbf U;\beta)$ denotes $J_k(\mathbf U;\mathcal D,\pi,\mathcal C_k,\beta)$, with each rollout initialized at $\mathbf x_k$. $\operatorname{Shift}$ shifts the control sequence forward and repeats its final input. $\operatorname{Clip}$ denotes global-norm gradient clipping, and $\mathcal P_{\mathcal U^H}$ projects onto the admissible control set, implemented by elementwise clipping for box constraints. The observed states and applied controls form $\mathbf X^{\mathrm{cl}}(\pi)$ and $\mathbf U^{\mathrm{cl}}(\pi)$, respectively.

\subsection{Simulation and Physical Execution}\label{simandphy}
The proposed contact-implicit MPC solver supports closed-loop execution in simulation and on physical hardware through a common state-feedback interface, as shown in Fig.~\ref{solver}. For the selected contact assignment $\pi^\star$, the solver takes the current robot and object states as input and returns the optimized control input $\mathbf u_k=\mathbf u_{0|k}^{\star}$. The differentiable contact model is used exclusively for prediction and gradient computation within the solver; the execution environment determines the subsequent system state.

In simulation, MuJoCo~\cite{6386109} provides the current state $\mathbf x_k$ to the solver. The optimized input $\mathbf u_k$ is then applied in MuJoCo, which advances the system using its native dynamics and returns $\mathbf x_{k+1}$. Thus, the next optimization is initialized from the simulated execution state rather than the state predicted by the differentiable model.

During real-world execution, measured or estimated robot and object states $\hat{\mathbf x}_k$ are supplied through the same interface. The optimized command is sent to the robot, and updated measurements provide feedback for the next solve. This separation between internal prediction and external execution allows the same optimization framework to operate in both settings. Replanning from the latest observations enables subsequent controls to respond to discrepancies between predicted and executed motion.
\begin{figure*}[t]
    \centering
    \includegraphics[width=0.98\linewidth]
    {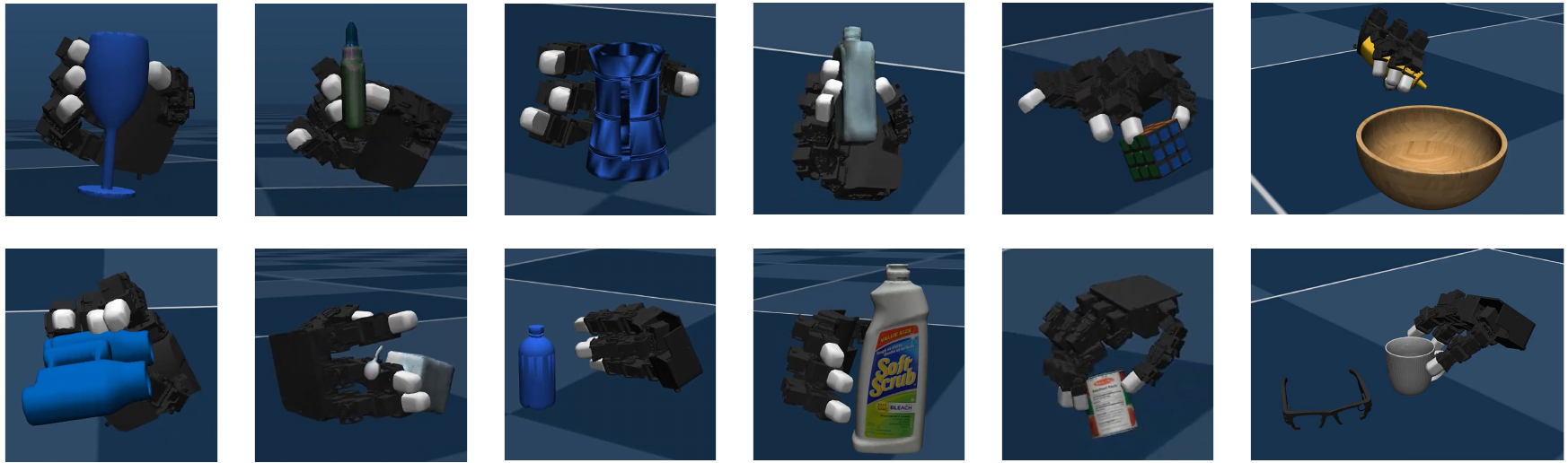}
    \caption{The simulated manipulation tasks constructed from human demonstrations selected from OakInk and HOT3D. The four-finger LEAP Hand performs the demonstrated manipulations across different object geometries and contact configurations.}
    \label{simulation_12envs}
\end{figure*}
\section{Simulation Experiments with a Four-Finger Dexterous Hand}
We evaluate the proposed framework using the LEAP Hand~\cite{Shaw-RSS-23} with all four fingers active, measuring task completion, object-tracking accuracy, and trajectory-generation cost. Transfer to reduced-finger configurations and other embodiments is evaluated in the following section.

\subsection{Experimental Setup}
We select 12 human demonstrations from OakInk~\cite{9880109} and HOT3D~\cite{11092663}, sampled at 30 Hz, to construct MuJoCo manipulation tasks, as shown in Fig.~\ref{simulation_12envs}. The demonstrations cover objects of varying sizes and geometries, as well as manipulation behaviors such as lifting and reorientation. Each demonstration provides an object-pose trajectory and human hand motion, from which we derive contact states and robot-side objectives, as described in Section~\ref{demonstration}. These tasks assess whether the controller can establish and maintain effective contact to reproduce the demonstrated object motion.

MuJoCo provides the execution dynamics and state feedback. At each control step, the robot and object states are passed to \Ours, which optimizes a control sequence using its internal differentiable contact model. We apply the first optimized input in MuJoCo, and the reference advances by one demonstration frame. The resulting state is then used to initialize the next contact-implicit MPC optimization.

The robot and object are initialized in a common coordinate frame aligned with the human demonstration. We evaluate two variants of our framework: \Ours (Fixed), which uses a prescribed contact assignment, and \Ours (H-adapt), which optimizes human fingertip selection and correspondence while keeping the robot contact sites fixed, as described in Section~\ref{bilevel}. Both variants use identical MPC objectives and solver settings.




\subsection{Baseline Methods}
We compare against four baselines that progressively address motion retargeting, contact awareness, physical dynamics, and policy learning: kinematic tracking, contact-aware retargeting, physics-based control optimization, and demonstration-guided policy learning.

\begin{itemize}
    \item \textbf{RangedIK}~\cite{10161311} combines exact targets, admissible goal ranges, and preferred targets in a multi-objective IK formulation. We use it for fingertip tracking to evaluate manipulation transfer through kinematic optimization without forward contact-dynamics optimization.

    \item \textbf{KMR}~\cite{lakshmipathy2025kinematic} uses non-isometric shape matching and contact-guided motion reconstruction to transfer contact regions across hands with different geometries and finger configurations. It evaluates contact-preserving morphology adaptation at the kinematic level.

    \item \textbf{SPIDER}~\cite{pan2511spider} converts human demonstrations into executable robot motion through physics-based optimization without task-specific policy training. Its sampling-based solver uses virtual contact guidance to improve physical feasibility. We compare this approach with our assignment-conditioned, gradient-based MPC in terms of task performance and computational cost.

    \item \textbf{OmniRetarget}~\cite{11696487} uses interaction meshes to preserve interactions during retargeting and generate motion references for RL. We adapt the pipeline to hand manipulation and train a separate policy for each task. Because this task-specific policy-learning setting differs from our contact-implicit MPC formulation, we include it as an RL-based reference rather than a direct baseline. We report its retargeting and policy-training costs separately from our MPC's online control computation.
\end{itemize}

For each task, all baselines and \Ours are evaluated over 50 trials using the same demonstration and target embodiment. Initial robot and object states and simulation dynamics parameters are matched across methods for each trial, and all methods are evaluated using identical success criteria.
\begin{table*}[t]
\centering
\caption{Overall comparison across 12 simulated manipulation tasks. Lower errors and solve times and higher success rates are better. OmniRetarget serves as an RL-based reference requiring task-specific training, whereas our method optimizes controls online through MPC.}
\label{tab:overall_sim}
\small
\setlength{\tabcolsep}{3.5pt}
\resizebox{\textwidth}{!}{%
\begin{tabular}{@{}lcccccccc@{}}
\toprule
\textbf{Method}
&
\makecell{\textbf{Mean pos.}\\\textbf{error (cm)} $\downarrow$}
&
\makecell{\textbf{Mean ori.}\\\textbf{error (rad)} $\downarrow$}
&
\makecell{\textbf{Final pos.}\\\textbf{error (cm)} $\downarrow$}
&
\makecell{\textbf{Final ori.}\\\textbf{error (rad)} $\downarrow$}
&
\makecell{\textbf{Solve time /}\\\textbf{opt. call (s)} $\downarrow$}
&
\makecell{\textbf{Total comp.}\\\textbf{time (s)} $\downarrow$}
&
\textbf{Samples}
&
\textbf{Success (\%)} $\uparrow$
\\
\midrule
RangedIK~\cite{10161311}
& 13.11 $\pm$ 3.81
& 0.84 $\pm$ 0.18
& 26.28 $\pm$ 8.51
& 1.32 $\pm$ 0.48
& \textbf{0.30} $\pm$ \textbf{0.02}
& \textbf{23.12} $\pm$ \textbf{1.59}
& --
& 33.67
\\

KMR~\cite{lakshmipathy2025kinematic}
& 7.24 $\pm$ 5.75
& 0.76 $\pm$ 0.56
& 14.75 $\pm$ 11.95
& 1.29 $\pm$ 0.90
& 18.49 $\pm$ 8.00
& 1324.47 $\pm$ 530.78
& --
& 58.33
\\

OmniRetarget~\cite{11696487}
& \textbf{2.37} $\pm$ \textbf{0.27}
& \textbf{0.10} $\pm$ \textbf{0.02}
& \textbf{5.10} $\pm$ \textbf{0.86}
& \textbf{0.18} $\pm$ \textbf{0.05}
& 69.07 $\pm$ 40.08
& 4095.12 $\pm$ 1245.40
& $\mathcal{O}(10^8)$
& 91.67
\\

SPIDER~\cite{pan2511spider}
& 6.06 $\pm$ 1.85
& 0.39 $\pm$ 0.12
& 9.66 $\pm$ 3.61
& 0.37 $\pm$ 0.22
& 7.92 $\pm$ 0.12
& 111.66 $\pm$ 1.91
& $\mathcal{O}(10^6)$
& 63.00
\\
\midrule
\Ours (Fixed)
& 6.40 $\pm$ 0.19
& 0.19 $\pm$ 0.01
& 7.62 $\pm$ 0.87
& 0.21 $\pm$ 0.06
& 0.59 $\pm$ 0.01
& 46.55 $\pm$ 0.61
& --
& \textbf{100.00}
\\

\Ours (H-adapt)
& 6.38 $\pm$ 0.19
& 0.18 $\pm$ 0.01
& 7.26 $\pm$ 0.95
& 0.18 $\pm$ 0.09
& 0.58 $\pm$ 0.01
& 46.28 $\pm$ 0.66
& --
& \textbf{100.00}
\\
\bottomrule
\end{tabular}%
}
\end{table*}

\subsection{Implementation Details}
The robot has 16 finger-joint DoFs and 6 actuated palm DoFs, controlled by normalized position-actuator commands $\mathbf{u}_k\in[-1,1]^{22}$. We set the MPC prediction horizon to $H=6$ and optimize the control sequence using Adam with an initial learning rate of $5\times10^{-3}$ and gradient clipping. Each contact-implicit MPC solve runs for at most $N_{\max}=40$ iterations. After at least 20 iterations, optimization terminates if either the relative cost improvement or the change in the first control input stays below its threshold for two consecutive evaluations. The contact-force SoftPlus parameter $\beta_l$ increases linearly from 6 to 10 over the maximum iteration budget, with the schedule restarted at each control step. The fingertip tracking objective uses a Huber threshold of $\delta_H=0.02\,\mathrm{m}$. Both the contact detection and surface projection thresholds are set to $d_{\mathrm{th}}=d_{\mathrm{proj}}=0.02\,\mathrm{m}$. The SDF surface-band penalty uses a band width of $\epsilon=0.003\,\mathrm{m}$ and a SoftPlus sharpness of $\beta_{\mathrm{SDF}}=30$.

All baselines use the same LEAP Hand model with fixed correspondences for the human thumb, index, middle, and ring fingers, excluding the little finger. All simulation experiments run on a single NVIDIA A100 GPU. RangedIK combines Cartesian fingertip objectives with axis-wise tolerances, joint-limit handling, and temporal-smoothness regularization. For KMR, we follow the pipeline of transferring dense MANO contacts to a continuous skinned robot-hand surface through intrinsic correspondences, followed by contact-aware IK, temporal refinement, and joint-limited spline fitting. Our LEAP Hand implementation uses MuJoCo, enforces physical joint limits during optimization, and adds sequential initialization and support for multi-object contact. SPIDER uses its official default settings of 16 sampling-based optimization iterations per MPC step and 1024 candidate control sequences per iteration. For OmniRetarget, we retain frame-wise interaction-mesh optimization, replace whole-body keypoints with four fingertip correspondences, and use object-surface anchors. To address the underconstrained hand-only setting, we add fingertip-position and contact-distance objectives while retaining temporal smoothness, joint limits, and non-penetration constraints. We use MuJoCo in place of the official Drake backend for kinematic computations.

\subsection{Evaluation Metrics}
We evaluate manipulation performance in terms of object-tracking accuracy, task success, and computational efficiency. At control step $k$, the object position and orientation errors are defined as
\begin{equation}
\begin{aligned}
    e_k^{\mathrm{pos}}
    &= \left\|\mathbf{t}_k^o-\bar{\mathbf{t}}_k^o\right\|_2,\\
    e_k^{\mathrm{ori}}
    &= 2\arccos\left(
    \operatorname{clip}\left(
    \left|(\mathbf{q}_k^o)^\top\bar{\mathbf{q}}_k^o\right|,
    0,1
    \right)
    \right),
\end{aligned}
\label{eq:experimental_tracking_errors}
\end{equation}
where the executed object pose is compared with the corresponding demonstration reference. Mean tracking errors are averaged over all control steps, while final errors are measured at the terminal step. For each task, continuous metrics are reported as mean and standard deviation across trials. Aggregate results report the average of the task-level means and the average of the within-task standard deviations across the 12 manipulation tasks.

A trial is considered successful when the required manipulation is completed while maintaining task-relevant contacts and satisfying predefined task-specific conditions, evaluated identically across all methods. Computational efficiency is evaluated using the average solve time per optimization call and the total time required to generate a single executable trajectory. For MorphMPC, we record the duration of each contact-implicit MPC optimization call and accumulate these times over the execution rollout. For SPIDER, which performs sampling-based optimization only at selected control steps, we similarly record the duration of each optimization call and their accumulated time. For OmniRetarget, total computation time includes task-specific policy training, and the reported per-step time is obtained by dividing this total by the number of executed steps. Thus, the reported computation times reflect the computational cost of retargeting a human demonstration into executable robot controls under a given contact assignment, including method-specific optimization or training.

We additionally report the sampling or training requirements of each method. For SPIDER, this is measured by the number of candidate control sequences evaluated, while for OmniRetarget, it is measured by the number of environment interaction steps during policy training. A dash indicates that neither control-sequence sampling nor policy training is required.

\begin{figure}[t]
    \centering
    \includegraphics[width=0.95\linewidth]
    {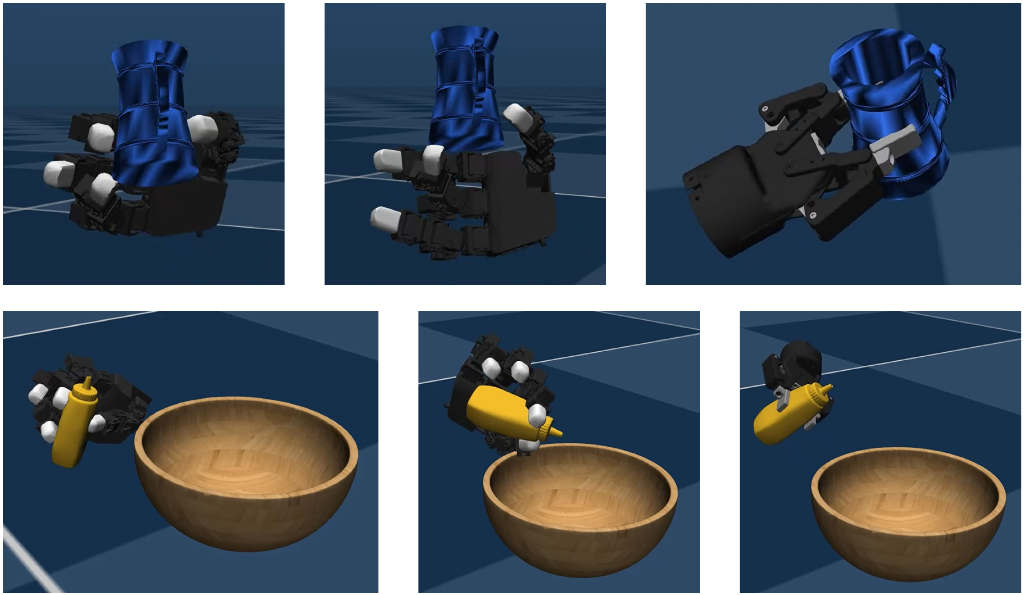}
    \caption{Cross-embodiment transfer of human demonstrations to three-finger LEAP Hand (left), two-finger LEAP Hand (middle), and Robotiq gripper (right) configurations. Each row shows the same manipulation task executed across different robot embodiments.}
    \label{fig:cross_embodiment}
\end{figure}

\subsection{Four-Finger Dexterous Hand Manipulation Performance}
Table~\ref{tab:overall_sim} summarizes the results across 12 manipulation tasks. Both MorphMPC variants achieve 100\% success, compared with 33.67\% for RangedIK, 58.33\% for KMR, and 63.00\% for SPIDER. MorphMPC (H-adapt) also achieves lower mean and final object-pose errors than both kinematic baselines.

Compared with SPIDER, MorphMPC (H-adapt) improves success by 37 percentage points and reduces mean orientation error from 0.39 to 0.18 rad. Final position and orientation errors decrease from 9.66 to 7.26 cm and from 0.37 to 0.18 rad, respectively, while mean position error remains comparable. SPIDER evaluates approximately $10^6$ candidate control sequences per trajectory, whereas MorphMPC optimizes controls through gradient-based dynamics rollouts. The average solve time per optimization call decreases from 7.92 to 0.58 s, and total computation time decreases from 111.66 to 46.28 s.

RangedIK requires less total computation time but achieves 33.67\% success and exhibits larger tracking errors. OmniRetarget achieves the lowest mean tracking errors but requires approximately $10^8$ environment interaction steps for task-specific policy training, with a total reported computation time of 4095.12 s. Its lower success is associated with task-specific policies that do not consistently complete the manipulation.

With all four fingers active, both fixed and adaptive assignments achieve 100\% success. MorphMPC (H-adapt) reduces final position error from 7.62 to 7.26 cm and final orientation error from 0.21 to 0.18 rad relative to MorphMPC (Fixed). These results indicate that lower object-tracking errors do not necessarily translate into higher task success, highlighting the importance of maintaining effective contacts during manipulation. The modest gains from adaptive assignment with all four fingers active further motivate its evaluation under more constrained robot morphologies in the following section.
\section{Cross-Embodiment Manipulation Transfer}
We evaluate cross-embodiment transfer of the same five-finger human demonstrations to three-finger and two-finger LEAP Hand configurations and a Robotiq gripper. All 12 tasks retain their original demonstrations and object-motion references, while the available contact sites and control inputs vary across embodiments. Fig.~\ref{fig:cross_embodiment} illustrates the execution of the same manipulation tasks across these three embodiments.

\subsection{Embodiments and Contact Assignments}
For the reduced-finger LEAP Hand configurations, each active finger contributes four actuated joints, alongside six actuated palm DoFs. The control inputs are therefore $\mathbf{u}_k\in\mathbb{R}^{18}$ for the three-finger configuration and $\mathbf{u}_k\in\mathbb{R}^{14}$ for the two-finger configuration, with inactive fingers held fixed. The Robotiq gripper uses $\mathbf{u}_k\in\mathbb{R}^{7}$, comprising six gripper-pose inputs and one coupled jaw-opening input. Its two contact sites thus share a single actuation DoF. The initial configuration is retargeted from the first demonstration frame using prescribed finger correspondences, with the robot pose aligned to the LEAP Hand palm or Robotiq gripper base. These correspondences can be adapted through outer-level contact assignment.

\begin{figure}
    \centering
    \includegraphics[width=\linewidth]{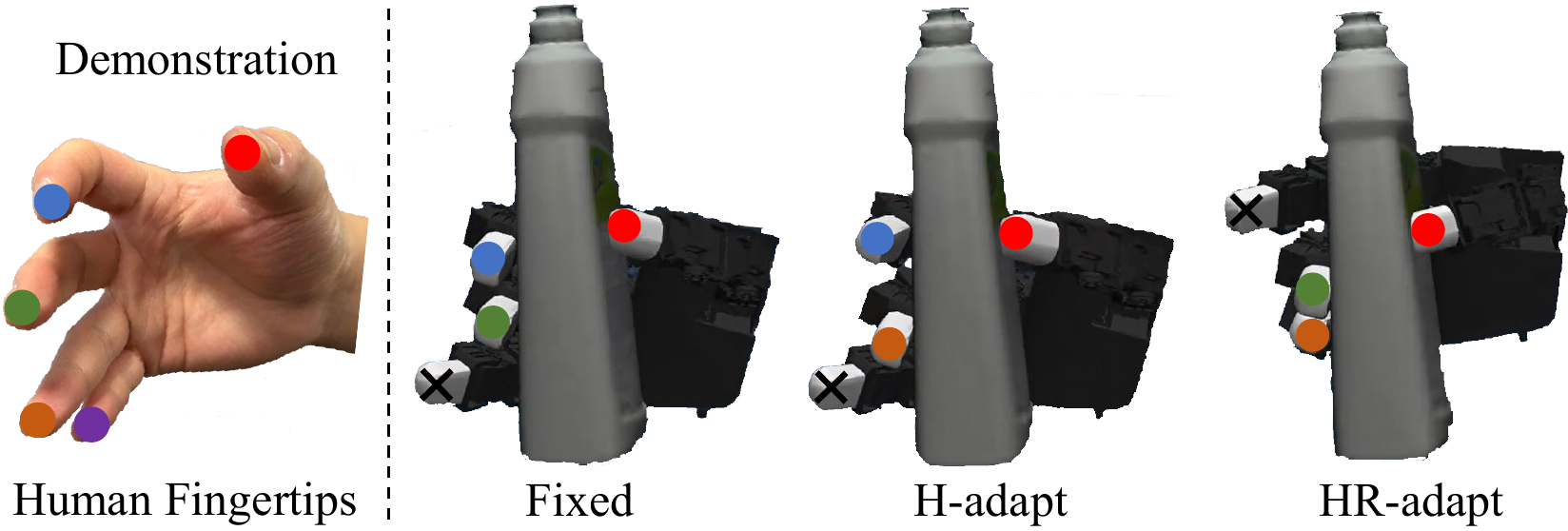}
    \caption{Contact-assignment strategies illustrated with three active robot fingers. Fixed uses prescribed anatomical correspondences. H-adapt selects human fingertips and their correspondences while keeping the active robot fingers fixed. HR-adapt additionally selects the active robot fingers. Colors indicate contact correspondences, and crosses denote inactive robot fingers.}
    \label{HR_adapt}
\end{figure}

\begin{table}[t]
\centering
\caption{Contact assignment search space across robot embodiments. $|\Pi_{\mathrm{H}}|$ and $|\Pi_{\mathrm{HR}}|$ denote the candidate set sizes for H-adapt and HR-adapt, respectively.}
\label{tab:assignment_space}
\begin{tabular}{lccc}
\hline
\textbf{Embodiment $\mathcal R$} &
\textbf{Contact sites} &
$|\Pi_{\mathrm{H}}|$ &
$|\Pi_{\mathrm{HR}}|$ \\
\hline
4-finger LEAP Hand & 4 & 5  & N/A \\
3-finger LEAP Hand & 3 & 10 & 40 \\
2-finger LEAP Hand & 2 & 10 & 60 \\
Robotiq gripper    & 2 & 10 & N/A \\
\hline
\end{tabular}
\end{table}

We consider three contact-assignment strategies, illustrated in Fig.~\ref{HR_adapt}. Fixed uses prescribed active robot fingers and their human fingertip correspondences. H-adapt selects human fingertips and their correspondences while keeping the active robot fingers fixed. HR-adapt additionally selects the active robot fingers, allowing both robot contact-site selection and correspondence adaptation. For the Robotiq gripper, we also generate kinematic reference trajectories. SPIDER and OmniRetarget follow their respective baseline configurations without the proposed adaptive contact-assignment procedure.

Table~\ref{tab:assignment_space} summarizes the admissible contact-assignment search spaces across embodiments. The candidate sets follow the morphology-dependent constraints described in Section~\ref{bilevel} and are evaluated through closed-loop contact-implicit MPC rollouts to select the assignment used for subsequent execution. HR-adapt does not apply to the four-finger LEAP Hand, where all fingers are active, or to the Robotiq gripper, whose two contact sites are fixed by its morphology.

The Robotiq gripper further evaluates transfer to a non-anthropomorphic embodiment with coupled actuation. Unlike the reduced-finger LEAP Hand configurations, its two contact sites are fixed by the gripper morphology. MorphMPC (H-adapt) selects which human fingertips correspond to these sites, while SPIDER and OmniRetarget follow their respective baseline configurations. Contact-implicit MPC then optimizes the gripper pose and coupled jaw opening using the same objective structure as the LEAP Hand configurations.

\begin{table*}[t]
\centering
\caption{Manipulation performance across embodiments. MorphMPC (Fixed) excludes the ring finger for three-finger and the middle and ring fingers for two-finger configurations. Other baselines use their default configurations. Bold indicates the best result per embodiment.}
\label{tab:embodiment_variation}
\small
\setlength{\tabcolsep}{4pt}
\resizebox{\textwidth}{!}{
\begin{tabular}{llccccccc}
\toprule
\textbf{Embodiment}
&
\textbf{Method}
&
\makecell{\textbf{Mean pos.}\\\textbf{error (cm)} $\downarrow$}
&
\makecell{\textbf{Mean ori.}\\\textbf{error (rad)} $\downarrow$}
&
\makecell{\textbf{Final pos.}\\\textbf{error (cm)} $\downarrow$}
&
\makecell{\textbf{Final ori.}\\\textbf{error (rad)} $\downarrow$}
&
\makecell{\textbf{Solve time /}\\\textbf{opt. call (s)} $\downarrow$}
&
\makecell{\textbf{Total comp.}\\\textbf{time (s)} $\downarrow$}
&
\textbf{Success (\%)} $\uparrow$
\\
\midrule

\multirow{4}{*}{3 Fingers}
& \Ours (HR-adapt)
& 5.91 $\pm$ 0.03
& 0.17 $\pm$ 0.01
& \textbf{4.25} $\pm$ \textbf{0.13}
& 0.19 $\pm$ 0.02
& 0.69 $\pm$ 0.01
& 52.60 $\pm$ 0.33
& \textbf{91.67}
\\
& \Ours (H-adapt)
& 5.67 $\pm$ 0.02
& 0.21 $\pm$ 0.01
& 7.37 $\pm$ 0.16
& 0.36 $\pm$ 0.02
& 0.63 $\pm$ 0.01
& 49.38 $\pm$ 0.21
& 82.17
\\
& \Ours (Fixed)
& 6.70 $\pm$ 0.03
& 0.22 $\pm$ 0.01
& 7.93 $\pm$ 0.15
& 0.39 $\pm$ 0.02
& \textbf{0.61} $\pm$ \textbf{0.01}
& \textbf{48.14} $\pm$ \textbf{0.21}
& 81.33
\\
& SPIDER
& 5.31 $\pm$ 0.82
& 0.33 $\pm$ 0.05
& 7.39 $\pm$ 1.66
& 0.38 $\pm$ 0.11
& 7.87 $\pm$ 0.04
& 119.07 $\pm$ 0.91
& 66.50
\\
& OmniRetarget
& \textbf{2.60} $\pm$ \textbf{0.11}
& \textbf{0.09} $\pm$ \textbf{0.02}
& 5.15 $\pm$ 0.28
& \textbf{0.11} $\pm$ \textbf{0.04}
& 61.09 $\pm$ 36.89
& 3992.98 $\pm$ 1149.38
& 75.00
\\

\midrule

\multirow{4}{*}{2 Fingers}
& \Ours (HR-adapt)
& 6.09 $\pm$ 0.01
& 0.21 $\pm$ 0.01
& 6.15 $\pm$ 0.05
& 0.38 $\pm$ 0.01
& 0.68 $\pm$ 0.01
& 52.29 $\pm$ 0.38
& \textbf{83.33}
\\
& \Ours (H-adapt)
& 7.07 $\pm$ 0.01
& 0.25 $\pm$ 0.01
& 11.14 $\pm$ 0.04
& 0.62 $\pm$ 0.01
& 0.62 $\pm$ 0.01
& 48.46 $\pm$ 0.14
& 75.00
\\
& \Ours (Fixed)
& 7.31 $\pm$ 0.01
& 0.25 $\pm$ 0.01
& 10.16 $\pm$ 0.02
& 0.62 $\pm$ 0.01
& \textbf{0.60} $\pm$ \textbf{0.01}
& \textbf{47.29} $\pm$ \textbf{0.07}
& 75.00
\\
& SPIDER
& 5.09 $\pm$ 0.65
& 0.36 $\pm$ 0.05
& 6.63 $\pm$ 1.24
& 0.45 $\pm$ 0.11
& 7.84 $\pm$ 0.04
& 118.67 $\pm$ 0.93
& 68.00
\\
& OmniRetarget
& \textbf{2.77} $\pm$ \textbf{0.20}
& \textbf{0.11} $\pm$ \textbf{0.02}
& \textbf{5.68} $\pm$ \textbf{0.61}
& \textbf{0.20} $\pm$ \textbf{0.05}
& 65.86 $\pm$ 37.57
& 3926.51 $\pm$ 996.60
& 74.60
\\

\midrule

\multirow{3}{*}{Robotiq}
& \Ours (H-adapt)
& 6.66 $\pm$ 0.01
& 0.25 $\pm$ 0.01
& 10.92 $\pm$ 0.01
& 0.24 $\pm$ 0.01
& \textbf{0.50} $\pm$ \textbf{0.00}
& \textbf{34.05} $\pm$ \textbf{0.03}
& \textbf{91.67}
\\
& \Ours (Fixed)
& 7.28 $\pm$ 0.01
& 0.24 $\pm$ 0.01
& 12.46 $\pm$ 0.01
& 0.26 $\pm$ 0.01
& 0.51 $\pm$ 0.00
& 37.48 $\pm$ 0.02
& 83.33
\\
& SPIDER
& 6.97 $\pm$ 0.22
& 0.65 $\pm$ 0.03
& 15.97 $\pm$ 0.75
& 1.09 $\pm$ 0.08
& 7.58 $\pm$ 0.04
& 116.65 $\pm$ 0.99
& 56.00
\\
& OmniRetarget
& \textbf{3.62} $\pm$ \textbf{0.68}
& \textbf{0.12} $\pm$ \textbf{0.03}
& \textbf{8.49} $\pm$ \textbf{2.37}
& \textbf{0.20} $\pm$ \textbf{0.07}
& 55.83 $\pm$ 18.89
& 3644.77 $\pm$ 834.19
& 85.17
\\

\bottomrule
\end{tabular}
}
\end{table*}

\subsection{Transfer to Reduced-Finger Configurations}
Table~\ref{tab:embodiment_variation} compares contact-assignment strategies across reduced-finger configurations. With three fingers, H-adapt increases success from 81.33\% to 82.17\% and reduces mean position error from 6.70 to 5.67 cm relative to Fixed. HR-adapt achieves 91.67\% success and reduces final position and orientation errors from 7.93 to 4.25 cm and from 0.39 to 0.19 rad, respectively. With two fingers, H-adapt slightly reduces mean position error but leaves success unchanged and increases final position error. HR-adapt instead increases success from 75.00\% to 83.33\% and reduces final position and orientation errors from 10.16 to 6.15 cm and from 0.62 to 0.38 rad. These results highlight the benefit of selecting robot fingers beyond adapting human fingertip correspondences.

Compared with SPIDER, HR-adapt achieves higher success and lower mean orientation and final pose errors in both configurations, although SPIDER achieves lower mean position errors. OmniRetarget achieves lower mean tracking errors, whereas HR-adapt achieves higher success without task-specific policy training. HR-adapt also achieves the lowest final position error among all evaluated methods in the three-finger configuration.

HR-adapt requires 52.60 and 52.29 s of total computation for the three- and two-finger configurations, respectively, compared with 119.07 and 118.67 s for SPIDER, yielding 2.3$\times$ speedups in both configurations. Per-call solve times decrease from 7.87 to 0.69 s and from 7.84 to 0.68 s, corresponding to 11.4$\times$ and 11.5$\times$ speedups. The smaller total-time gains reflect differences in optimization frequency: SPIDER does not optimize at every execution step, whereas \Ours replans at each control step. Compared with OmniRetarget's training-inclusive totals of 3992.98 and 3926.51 s, the reported computation times correspond to 75.9$\times$ and 75.1$\times$ speedups, respectively. Overall, \Ours maintains computational efficiency across reduced-finger configurations.

The success gains in reduced-finger configurations contrast with the four-finger benchmark, where both Fixed and H-adapt achieve 100\% success. This suggests that task-dependent robot finger selection is particularly valuable when fewer fingers participate in manipulation.

\subsection{Transfer to a Parallel-Jaw Gripper}


Table~\ref{tab:embodiment_variation} reports results for the Robotiq gripper with coupled actuation. \Ours{} (H-adapt) increases success from 83.33\% to 91.67\% relative to Fixed, while reducing mean position error from 7.28 to 6.66 cm and final position error from 12.46 to 10.92 cm. These improvements demonstrate the benefit of adapting human fingertip correspondences even when the robot contact sites remain fixed.

H-adapt achieves higher success than SPIDER (56.00\%) and OmniRetarget (85.17\%), although OmniRetarget achieves lower tracking errors. Compared with SPIDER, H-adapt reduces mean orientation error from 0.65 to 0.25 rad and final orientation error from 1.09 to 0.24 rad. Final position error decreases from 15.97 to 10.92 cm, while mean position error remains comparable.

Total computation time decreases to 34.05 s, compared with 116.65 s for SPIDER and 3644.77 s for OmniRetarget, corresponding to 3.4$\times$ and 107.0$\times$ speedups, respectively. The OmniRetarget comparison includes task-specific policy training. Per-call solve time decreases from 7.58 s for SPIDER to 0.50 s, yielding a 15.2$\times$ speedup; as in the reduced-finger experiments, SPIDER's less frequent optimization accounts for the smaller total-time gain.

Together with the hand experiments, these results demonstrate transfer across different contact geometries and actuation structures within a unified contact-implicit MPC formulation, without task-specific policy training.
\section{Physical Robot Experiments}
We evaluate the framework on four real-world manipulation tasks involving binoculars, a bottle, a cleanser, and a wineglass. Transferring the same demonstrations to four-finger and two-finger configurations tests morphology-aware contact adaptation and cross-embodiment transfer on hardware. Following Section~\ref{simandphy}, we deploy the same contact-implicit MPC solver using measured state feedback.

\subsection{Hardware and State Estimation}
\begin{figure}[t]
    \centering
    \includegraphics[width=0.95\linewidth]{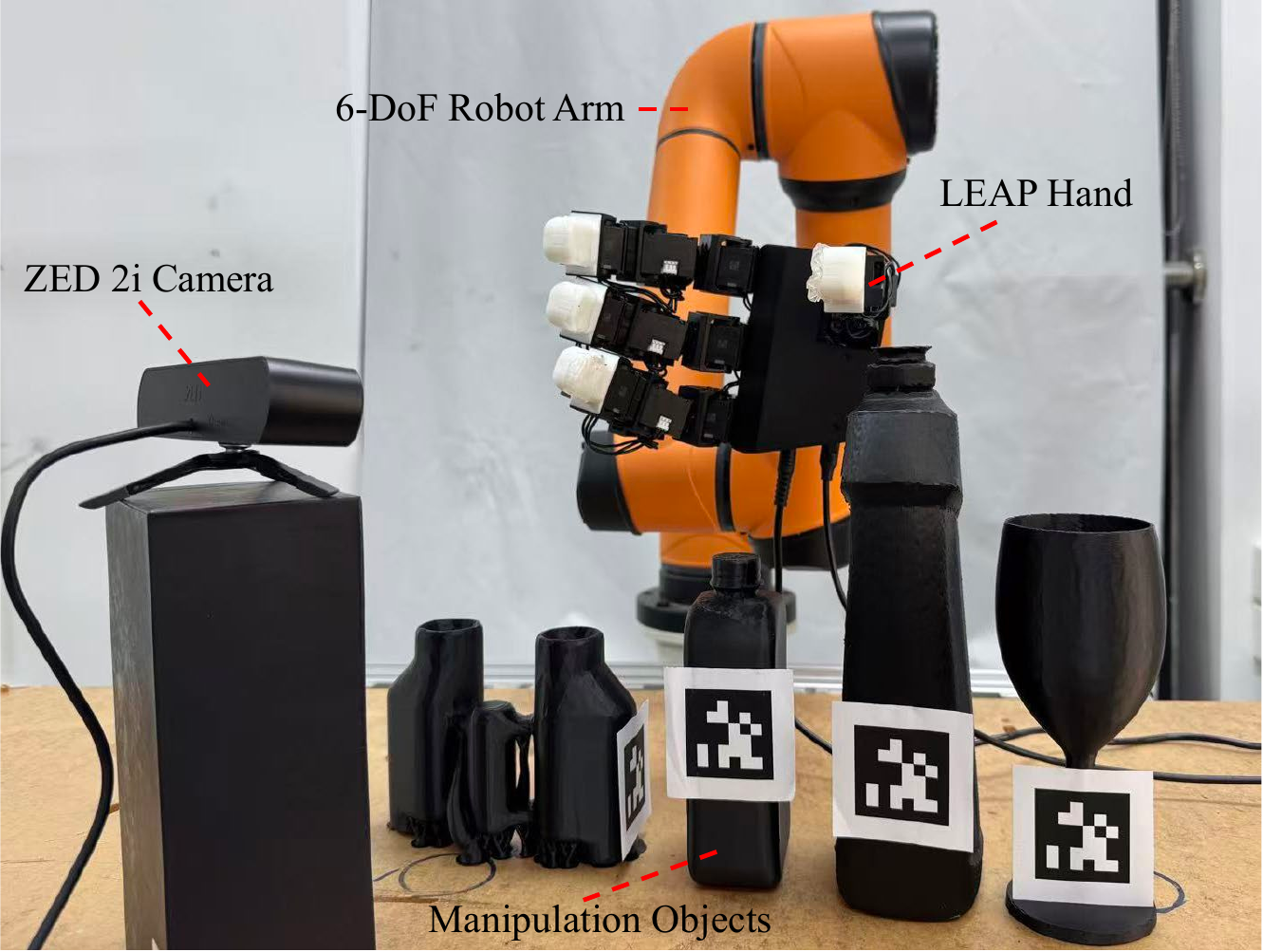}
    \caption{Physical experimental platform comprising a six-DoF robot arm, a wrist-mounted LEAP Hand, and a ZED camera. Object-mounted AprilTags provide pose measurements for closed-loop control.}
    \label{real_world}
\end{figure}

The platform comprises a 6-DoF robot arm, a LEAP Hand, and a ZED 2i camera, as shown in Fig.~\ref{real_world}. We attach thin silicone pads to the fingertips to increase friction and improve grasp stability~\cite{lu2021systematic}. All physical experiments run on a laptop equipped with an NVIDIA RTX 4060 Laptop GPU, which communicates with the robot arm via Ethernet.

The camera captures rectified images at 720p and 30 Hz. Object poses are estimated from attached AprilTags~\cite{7759617} using calibrated transformations between the tags and object CAD-model frames. The camera-to-base transformation is calibrated using a flange-mounted AprilTag and the robot-reported flange pose. The calibrated flange-to-palm transformation relates the arm pose to the hand model. The initial physical object pose is aligned with the first demonstration frame to establish a common planning frame.

Object linear and angular velocities are estimated by finite differencing successive valid object poses, with angular velocity computed from the relative rotation between successive orientation quaternions. The time interval is measured between state updates using a monotonic clock. Velocities are initialized to zero when no previous observation is available or when the update interval falls outside $10^{-4}<\Delta t<2$ s. Pose measurements with invalid tag detections, reprojection RMS errors exceeding 2 pixels, unresolved pose ambiguity, or an age exceeding 250 ms are rejected. Control execution proceeds only when valid object-pose feedback is available.

At each control step, the estimated object state, robot flange pose, and measured finger joint positions and velocities initialize the contact-implicit MPC prediction model. Fingertip positions are obtained through forward kinematics. Updated measurements are acquired after each confirmed control action and used for subsequent optimization.

\subsection{Deployment and Evaluation Protocol}
The arm and hand are initialized to task-specific palm poses and finger configurations. The four-finger configuration activates all LEAP Hand fingers, whereas the two-finger configuration uses the contact assignment selected in simulation. Only the selected fingers contribute to the tracking and contact objectives, while inactive fingers remain open to avoid unintended contact.

The contact-implicit MPC input comprises six palm-pose components and four joint inputs per active finger, giving $\mathbf{u}_k\in\mathbb{R}^{22}$ and $\mathbf{u}_k\in\mathbb{R}^{14}$ for the four-finger and two-finger configurations, respectively. The optimized palm target is transformed into the flange frame using the calibrated mounting transformation and converted into arm joint targets through IK. Finger targets are mapped to LEAP Hand motor coordinates. Arm translation and rotation, finger-joint increments, and absolute joint positions are bounded before execution. At each control step, the arm executes its target first, followed by the finger motion after arm execution is confirmed. The resulting robot and object measurements are then used to initialize the next MPC solve.

The controller uses the same prediction horizon, learning rate, optimization budget, contact-force annealing schedule, and early-stopping criteria as in simulation. For selected tasks, the demonstration trajectories are uniformly downsampled while preserving their endpoints. Object poses, fingertip positions, and contact labels retain consistent frame indices, and the reference advances after each confirmed control step.

We compare \Ours with SPIDER over five trials per task and finger configuration, using the same success criteria and tracking metrics as in simulation. Unlike the simulation experiments, both methods optimize controls using updated state feedback at every control step during physical execution. Mean tracking errors are computed from valid observations acquired after each confirmed control action, while final errors are evaluated at the last valid observation. Reported solve times include contact-implicit MPC optimization only, excluding compilation, communication, and physical execution.

\begin{table*}[t]
\centering
\caption{Physical robot results.}
\label{tab:real_world}
\small
\setlength{\tabcolsep}{4.5pt}
\begin{tabular}{lcccccc}
\toprule
\textbf{Method}
&
\makecell{\textbf{Mean pos.}\\\textbf{error (cm)} $\downarrow$}
&
\makecell{\textbf{Mean ori.}\\\textbf{error (rad)} $\downarrow$}
&
\makecell{\textbf{Final pos.}\\\textbf{error (cm)} $\downarrow$}
&
\makecell{\textbf{Final ori.}\\\textbf{error (rad)} $\downarrow$}
&
\makecell{\textbf{Solve time /}\\\textbf{opt. call (s)} $\downarrow$}
&
\textbf{Success $\uparrow$}
\\
\midrule
\multicolumn{7}{l}{\textbf{Binoculars}}\\
4-Finger SPIDER
& 8.31 $\pm$ 0.25
& 0.58 $\pm$ 0.04
& 17.27 $\pm$ 0.80
& 1.14 $\pm$ 0.11
& 10.87 $\pm$ 0.39
& 1/5
\\
4-Finger Ours
& \textbf{5.56} $\pm$ \textbf{1.02}
& \textbf{0.46} $\pm$ \textbf{0.06}
& \textbf{9.93} $\pm$ \textbf{1.92}
& \textbf{0.73} $\pm$ \textbf{0.21}
& \textbf{0.50} $\pm$ \textbf{0.06}
& \textbf{3/5}
\\
2-Finger SPIDER
& \textbf{8.74} $\pm$ \textbf{0.08}
& 0.75 $\pm$ 0.02
& 18.72 $\pm$ 0.34
& 1.64 $\pm$ 0.05
& 9.71 $\pm$ 0.11
& 1/5
\\
2-Finger Ours
& 9.50 $\pm$ 0.35
& \textbf{0.61} $\pm$ \textbf{0.13}
& \textbf{18.70} $\pm$ \textbf{2.41}
& \textbf{1.10} $\pm$ \textbf{0.44}
& \textbf{0.39} $\pm$ \textbf{0.01}
& \textbf{3/5}
\\
\midrule

\multicolumn{7}{l}{\textbf{Bottle}}\\
4-Finger SPIDER
& 5.14 $\pm$ 0.48
& 0.29 $\pm$ 0.08
& 7.51 $\pm$ 2.80
& 0.39 $\pm$ 0.11
& 7.74 $\pm$ 0.13
& 5/5
\\
4-Finger Ours
& \textbf{1.35} $\pm$ \textbf{0.23}
& \textbf{0.16} $\pm$ \textbf{0.01}
& \textbf{1.71} $\pm$ \textbf{0.22}
& \textbf{0.17} $\pm$ \textbf{0.04}
& \textbf{0.66} $\pm$ \textbf{0.01}
& 5/5
\\
2-Finger SPIDER
& 4.83 $\pm$ 1.69
& 0.20 $\pm$ 0.04
& 12.48 $\pm$ 5.17
& 0.31 $\pm$ 0.09
& 7.67 $\pm$ 0.07
& 3/5
\\
2-Finger Ours
& \textbf{3.19} $\pm$ \textbf{1.30}
& \textbf{0.17} $\pm$ \textbf{0.05}
& \textbf{6.28} $\pm$ \textbf{2.80}
& \textbf{0.17} $\pm$ \textbf{0.08}
& \textbf{0.61} $\pm$ \textbf{0.04}
& 3/5
\\

\midrule
\multicolumn{7}{l}{\textbf{Cleanser}}\\
4-Finger SPIDER
& 8.27 $\pm$ 0.50
& 0.23 $\pm$ 0.04
& 18.45 $\pm$ 1.55
& \textbf{0.55} $\pm$ \textbf{0.14}
& 14.26 $\pm$ 0.15
& 4/5
\\
4-Finger Ours
& \textbf{3.57} $\pm$ \textbf{1.08}
& \textbf{0.18} $\pm$ \textbf{0.07}
& \textbf{5.56} $\pm$ \textbf{1.75}
& 0.56 $\pm$ 0.25
& \textbf{0.42} $\pm$ \textbf{0.01}
& \textbf{5/5}
\\
2-Finger SPIDER
& 7.39 $\pm$ 0.60
& 0.26 $\pm$ 0.04
& 16.44 $\pm$ 1.77
& 0.50 $\pm$ 0.16
& 11.25 $\pm$ 0.24
& 3/5
\\
2-Finger Ours
& \textbf{6.70} $\pm$ \textbf{1.07}
& \textbf{0.21} $\pm$ \textbf{0.06}
& \textbf{12.72} $\pm$ \textbf{3.46}
& \textbf{0.20} $\pm$ \textbf{0.18}
& \textbf{0.39} $\pm$ \textbf{0.01}
& \textbf{5/5}
\\
\midrule
\multicolumn{7}{l}{\textbf{Wineglass}}\\
4-Finger SPIDER
& 5.14 $\pm$ 1.94
& 0.27 $\pm$ 0.06
& 11.87 $\pm$ 5.55
& 0.43 $\pm$ 0.12
& 14.44 $\pm$ 0.70
& 1/5
\\
4-Finger Ours
& \textbf{2.76} $\pm$ \textbf{0.80}
& \textbf{0.20} $\pm$ \textbf{0.07}
& \textbf{5.44} $\pm$ \textbf{2.80}
& \textbf{0.18} $\pm$ \textbf{0.09}
& \textbf{0.43} $\pm$ \textbf{0.13}
& \textbf{5/5}
\\
2-Finger SPIDER
& 5.78 $\pm$ 0.76
& 0.23 $\pm$ 0.10
& 14.13 $\pm$ 1.48
& 0.38 $\pm$ 0.21
& 11.73 $\pm$ 0.42
& 1/5
\\
2-Finger Ours
& \textbf{5.62} $\pm$ \textbf{1.45}
& \textbf{0.18} $\pm$ \textbf{0.08}
& \textbf{11.76} $\pm$ \textbf{4.08}
& \textbf{0.24} $\pm$ \textbf{0.17}
& \textbf{0.38} $\pm$ \textbf{0.02}
& \textbf{4/5}
\\
\bottomrule
\end{tabular}
\end{table*}
\subsection{Physical Manipulation Performance}
\begin{figure}[t]
    \centering
    \includegraphics[width=\linewidth]
    {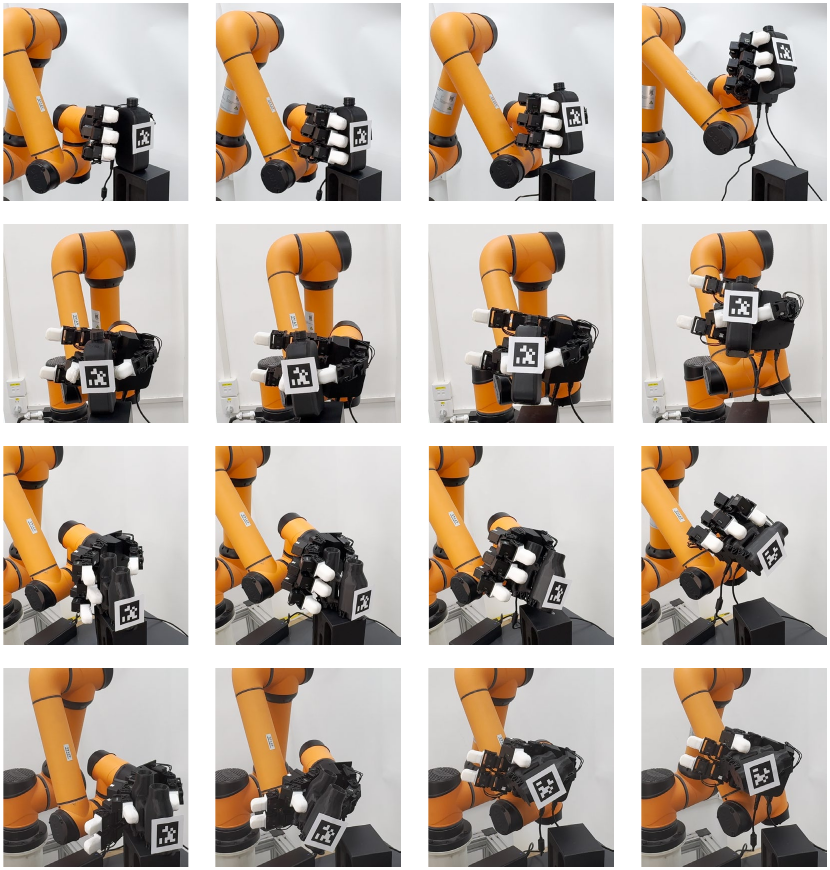}
    \caption{Representative physical manipulation sequences generated by the proposed framework. Each row shows successive stages of an execution, progressing from left to right. The robot lifts and reorients objects using demonstration-guided MPC with measured state feedback.}
    \label{real_world_exp}
\end{figure}

Fig.~\ref{real_world_exp} shows representative physical executions, and Table~\ref{tab:real_world} summarizes the results. \Ours succeeds in 33 of 40 trials (82.5\%), compared with 19 of 40 (47.5\%) for SPIDER. With four fingers, \Ours succeeds in 18 of 20 trials, compared with 11 for SPIDER. With two fingers, the corresponding success counts are 15 and 8 out of 20 trials, respectively.

These results highlight the importance of adapting contact interactions and updating controls from measured state feedback. \Ours selects contact assignments based on their closed-loop manipulation performance and adjusts the control inputs as the hand-object configuration evolves. Object-relative fingertip targets further adapt to deviations in the measured object pose. Together, these mechanisms support task completion by maintaining task-relevant contacts rather than relying solely on geometric trajectory tracking.

Task-level results further illustrate these improvements. For the wineglass, \Ours succeeds in all five four-finger trials and four of five two-finger trials, compared with one of five for SPIDER in each configuration. In the four-finger configuration, final position and orientation errors decrease from 11.87 to 5.44 cm and from 0.43 to 0.18 rad, respectively. For the cleanser, \Ours succeeds in all trials under both configurations, with two-finger final errors decreasing from 16.44 to 12.72 cm and from 0.50 to 0.20 rad. For the binoculars, success improves from one to three trials out of five in both configurations, despite a higher mean position error in the two-finger setting. Overall, \Ours achieves higher task success and generally lower final pose errors across objects and hand configurations.

\Ours also reduces the computation required for closed-loop control. Average solve times per optimization call range from 0.39 to 0.66 s, compared with 7.67 to 14.44 s for SPIDER. By optimizing controls through differentiable dynamics and reusing local contact quantities, \Ours avoids sampling candidate control sequences at each optimization. Overall, the physical experiments demonstrate improved task success and lower optimization cost across both hand configurations using a shared contact-implicit MPC formulation.
\section{Discussion}
\subsection{Morphology-Aware Transfer and Demonstration Reuse}
Differences in robot morphology determine which demonstrated contacts can be reproduced and how they should be assigned. The improvements over fixed assignments, particularly in reduced-finger configurations, indicate that adapting human fingertip correspondences and selecting active robot fingers can improve task success and tracking accuracy. The Robotiq experiments further demonstrate that the same control formulation accommodates different contact geometries and coupled actuation.

These findings highlight the potential for scaling demonstration reuse across robot embodiments. Human demonstrations provide shared object-motion references and contact information, while morphology-adaptive assignment determines how the available robot contact sites realize the demonstrated manipulation. This decoupling reduces the need for embodiment-specific demonstrations and manually prescribed correspondences, although robot-specific dynamics models and contact-site definitions remain necessary. It also provides a basis for reusing demonstration libraries across different robotic end effectors.

\subsection{Training-Free Control for New Manipulation Tasks}
\Ours generates executable controls from demonstration-derived objectives without an intermediate robot reference trajectory or task-specific policy training. Across the evaluated tasks, gradient-based optimization achieves high task success with lower solve times than sampling-based control optimization.

This formulation offers a practical route to adapting manipulation behaviors as tasks and robot embodiments change. Rather than collecting new robot demonstrations or training a separate policy for each task, a new demonstration defines the desired object motion and contact interactions, which are transferred through assignment selection and contact-implicit MPC. This could facilitate scalable trajectory generation for diverse manipulation tasks and provide robot-specific data for subsequent policy learning, although the latter is not evaluated here. The tradeoff is the computational cost of online optimization, whereas trained policies may offer lower inference latency when repeatedly executing the same task.

\subsection{Closed-Loop Deployment and Computational Cost}
\Ours replans from measured robot and object states at each control step, allowing control inputs to respond to tracking errors and discrepancies between predicted and executed motion. Differentiable contact dynamics and reuse of local contact quantities reduce the computation required for each optimization, supporting feedback-driven manipulation without candidate-control sampling.

Physical experiments achieve mean MPC solve times of 0.39-0.66 s per control step on a laptop GPU. These results reduce the optimization burden of closed-loop execution, although the overall control interval also depends on sensing, communication, and physical robot motion. Further reductions in computation time could enable more frequent replanning and improve responsiveness during contact-rich manipulation.

\subsection{Limitations and Future Directions}
\Ours requires object geometry and pose estimates for demonstration processing and closed-loop execution. Object CAD models are also used to construct the primitive approximations for SDF-based contact objectives. Although geometry and pose annotations are available in some demonstration datasets, reliance on these inputs limits applicability to less structured recordings and environments. Future work could integrate multi-view reconstruction or RGB-D shape estimation with visual pose tracking to recover object geometry and motion directly from observations~\cite{9681221}, followed by automatic fitting of SDF primitives.

The current framework enumerates candidate contact assignments and evaluates them through closed-loop contact-implicit MPC rollouts. This approach is practical for the relatively small candidate sets considered in this work and allows assignments to be selected based on their execution performance. However, the computational cost increases with the number of candidates, potentially limiting scalability to more complex robot morphologies. Future work could investigate more efficient assignment search strategies to reduce this overhead while preserving morphology-aware adaptation.

Compliant contact modeling introduces a tradeoff between penetration accuracy and numerical robustness. Increasing contact stiffness can reduce penetration but complicates numerical integration and differentiation~\cite{9954919,pang2023global}, while excessive damping may distort contact responses~\cite{10161519}. Adaptive contact parameters and more robust differentiation schemes could improve physical accuracy while preserving useful control gradients.

The current contact objectives represent fingertips as points and encourage contact through tracking and SDF proximity. This approximation does not explicitly account for contact-normal alignment, contact-patch geometry, or the forces required to sustain manipulation. Future work could incorporate fingertip surface geometry and contact-normal objectives~\cite{rosales2011synthesizing}, together with tactile feedback and force-tracking objectives to improve contact regulation~\cite{10187696}.

\section{Conclusion}


We present \Ours, a morphology-aware framework that couples contact assignment with differentiable contact-implicit MPC for cross-embodiment manipulation transfer. Its bilevel formulation selects human-to-robot correspondences based on closed-loop task performance, linking morphology adaptation to execution capabilities without intermediate robot reference trajectories or task-specific policy training.

Experiments on 12 simulated tasks demonstrated transfer across dexterous hands, reduced-finger configurations, and a parallel-jaw gripper. Adaptive contact assignment improved success, particularly under reduced contact availability. In the reduced-finger and gripper experiments, \Ours achieved higher success and computation speedups of 85$\times$ over the RL-based baseline, including its policy-training cost. Physical experiments further demonstrated direct deployment of the same contact-implicit MPC solver with measured state feedback, without additional policy adaptation or fine-tuning. These results support scalable demonstration reuse across embodiments while reducing reliance on embodiment-specific data collection and policy training.

Future work will address uncertainty in object geometry and state estimation, improve contact-assignment efficiency, and incorporate tactile force feedback. We will also investigate using \Ours to collect diverse robot manipulation trajectories from human demonstrations for foundation model training across tasks and embodiments.
\section{Acknowledgment}
C. Li would like to thank Dr. L. Yu and Mr. L. Qiao for their help with the experiments.


\bibliographystyle{IEEEtran}
\balance
\bibliography{IEEEabrv, ref}

\begin{thebibliography}{10}
\providecommand{\url}[1]{#1}
\csname url@samestyle\endcsname
\providecommand{\newblock}{\relax}
\providecommand{\bibinfo}[2]{#2}
\providecommand{\BIBentrySTDinterwordspacing}{\spaceskip=0pt\relax}
\providecommand{\BIBentryALTinterwordstretchfactor}{4}
\providecommand{\BIBentryALTinterwordspacing}{\spaceskip=\fontdimen2\font plus
\BIBentryALTinterwordstretchfactor\fontdimen3\font minus \fontdimen4\font\relax}
\providecommand{\BIBforeignlanguage}[2]{{%
\expandafter\ifx\csname l@#1\endcsname\relax
\typeout{** WARNING: IEEEtran.bst: No hyphenation pattern has been}%
\typeout{** loaded for the language `#1'. Using the pattern for}%
\typeout{** the default language instead.}%
\else
\language=\csname l@#1\endcsname
\fi
#2}}
\providecommand{\BIBdecl}{\relax}
\BIBdecl

\bibitem{pmlr-v229-mandlekar23a}
A.~Mandlekar \emph{et~al.}, ``{MimicGen}: A data generation system for scalable robot learning using human demonstrations,'' in \emph{Proc. Conf. Robot Learn.}, Atlanta, GA, USA, Nov. 2023, pp. 1820--1864.

\bibitem{lepert2025phantom}
M.~Lepert, J.~Fang, and J.~Bohg, ``Phantom: Training robots without robots using only human videos,'' in \emph{Proc. Conf. Robot Learn.}, Seoul, South Korea, Sep. 2025, pp. 4545--4565.

\bibitem{TaoT-RSS-25}
T.~Tao, M.~K. Srirama, J.~J. Liu, K.~Shaw, and D.~Pathak, ``{DexWild}: Dexterous human interactions for in-the-wild robot policies,'' in \emph{Proc. Robot., Sci. Syst.}, Los Angeles, CA, USA, Jun. 2025.

\bibitem{MuJ-RSS-26}
J.~Mu \emph{et~al.}, ``{DexImit}: Learning bimanual dexterous manipulation from monocular human videos,'' in \emph{Proc. Robot., Sci. Syst.}, Sydney, Australia, Jul. 2026.

\bibitem{11128322}
G.~Papagiannis, N.~Di~Palo, P.~Vitiello, and E.~Johns, ``{R+X}: Retrieval and execution from everyday human videos,'' in \emph{Proc. IEEE Int. Conf. Robot. Autom.}, Atlanta, GA, USA, May 2025, pp. 8284--8290.

\bibitem{singh2025hand}
H.~G. Singh \emph{et~al.}, ``Hand-object interaction pretraining from videos,'' in \emph{Proc. IEEE Int. Conf. Robot. Autom.}, Atlanta, GA, USA, May 2025, pp. 3352--3360.

\bibitem{chong2021learning}
E.~Chong, L.~Zhang, and V.~J. Santos, ``A learning-based harmonic mapping: Framework, assessment, and case study of human-to-robot hand pose mapping,'' \emph{Int. J. Robot. Res.}, vol.~40, no. 2-3, pp. 534--557, Feb. 2021.

\bibitem{meattini2022human}
R.~Meattini, R.~Suarez, G.~Palli, and C.~Melchiorri, ``Human to robot hand motion mapping methods: Review and classification,'' \emph{IEEE Trans. Robot.}, vol.~39, no.~2, pp. 842--861, Apr. 2023.

\bibitem{pang2023global}
T.~Pang, H.~T. Suh, L.~Yang, and R.~Tedrake, ``Global planning for contact-rich manipulation via local smoothing of quasi-dynamic contact models,'' \emph{IEEE Trans. Robot.}, vol.~39, no.~6, pp. 4691--4711, Dec. 2023.

\bibitem{huang2023autogenerated}
E.~Huang, X.~Cheng, Y.~Mao, A.~Gupta, and M.~T. Mason, ``Autogenerated manipulation primitives,'' \emph{Int. J. Robot. Res.}, vol.~42, no.~6, pp. 433--458, May 2023.

\bibitem{li2025maniptrans}
K.~Li, P.~Li, T.~Liu, Y.~Li, and S.~Huang, ``{ManipTrans}: Efficient dexterous bimanual manipulation transfer via residual learning,'' in \emph{Proc. IEEE/CVF Conf. Comput. Vis. Pattern Recognit.}, Nashville, TN, USA, Jun. 2025, pp. 6991--7003.

\bibitem{mandi2025dexmachina}
Z.~Mandi, Y.~Hou, D.~Fox, Y.~Narang, A.~Mandlekar, and S.~Song, ``{D}ex{M}achina: Functional retargeting for bimanual dexterous manipulation,'' in \emph{Proc. Int. Conf. Mach. Learn.}, Seoul, South Korea, Jul. 2026, pp. 86\,198--86\,213.

\bibitem{pmlr-v305-lum25a}
T.~G.~W. Lum, O.~Y. Lee, K.~Liu, and J.~Bohg, ``Crossing the human-robot embodiment gap with sim-to-real {RL} using one human demonstration,'' in \emph{Proc. Conf. Robot Learn.}, Seoul, South Korea, Sep. 2025, pp. 4418--4441.

\bibitem{ibarz2021train}
J.~Ibarz, J.~Tan, C.~Finn, M.~Kalakrishnan, P.~Pastor, and S.~Levine, ``How to train your robot with deep reinforcement learning: lessons we have learned,'' \emph{Int. J. Robot. Res.}, vol.~40, no. 4-5, pp. 698--721, Apr. 2021.

\bibitem{Qin-RSS-23}
Y.~Qin \emph{et~al.}, ``{AnyTeleop}: A general vision-based dexterous robot arm-hand teleoperation system,'' in \emph{Proc. Robot., Sci. Syst.}, Daegu, South Korea, Jul. 2023.

\bibitem{10161311}
Y.~Wang, P.~Praveena, D.~Rakita, and M.~Gleicher, ``{RangedIK}: An optimization-based robot motion generation method for ranged-goal tasks,'' in \emph{Proc. IEEE Int. Conf. Robot. Autom.}, London, U.K., May 2023, pp. 9700--9706.

\bibitem{shaw2024learning}
K.~Shaw, S.~Bahl, A.~Sivakumar, A.~Kannan, and D.~Pathak, ``Learning dexterity from human hand motion in internet videos,'' \emph{Int. J. Robot. Res.}, vol.~43, no.~4, pp. 513--532, Apr. 2024.

\bibitem{6579761}
D.~Prattichizzo, M.~Malvezzi, M.~Gabiccini, and A.~Bicchi, ``On motion and force controllability of precision grasps with hands actuated by soft synergies,'' \emph{IEEE Trans. Robot.}, vol.~29, no.~6, pp. 1440--1456, Dec. 2013.

\bibitem{lakshmipathy2025kinematic}
A.~S. Lakshmipathy, J.~K. Hodgins, and N.~S. Pollard, ``Kinematic motion retargeting for contact-rich anthropomorphic manipulations,'' \emph{ACM Trans. Graph.}, vol.~44, no.~2, Apr. 2025, {A}rt. no. 14.

\bibitem{11696487}
L.~Yang \emph{et~al.}, ``{OmniRetarget}: Interaction-preserving data generation for humanoid whole-body loco-manipulation and scene interaction,'' in \emph{Proc. IEEE Int. Conf. Robot. Autom.}, Vienna, Austria, Jun. 2026, pp. 11\,691--11\,698.

\bibitem{sadjadpour2026morphometric}
T.~Sadjadpour \emph{et~al.}, ``{Morphometric Imitation}: From morphology and contact aware hand retargeting to sim-to-real visuomotor policy,'' 2026, \emph{arXiv:2609.28660}.

\bibitem{11128433}
A.~H. Li, P.~Culbertson, V.~Kurtz, and A.~D. Ames, ``{DROP}: Dexterous reorientation via online planning,'' in \emph{Proc. IEEE Int. Conf. Robot. Autom.}, Atlanta, GA, USA, May 2025, pp. 14\,299--14\,306.

\bibitem{pan2511spider}
C.~Pan \emph{et~al.}, ``{SPIDER}: Scalable physics-informed dexterous retargeting,'' in \emph{Proc. IEEE/RSJ Int. Conf. Intell. Robots Syst.}, Pittsburgh, PA, USA, Sep. 2026, pp. 8827--8834.

\bibitem{11455929}
H.~Gupta, M.~A. Mirzaee, and W.~Yuan, ``{Grasp to Act}: Dexterous grasping for tool use in dynamic settings,'' \emph{IEEE Robot. Autom. Lett.}, vol.~11, no.~5, pp. 6288--6295, May 2026.

\bibitem{10614849}
A.~Aydinoglu, A.~Wei, W.-C. Huang, and M.~Posa, ``Consensus complementarity control for multicontact {MPC},'' \emph{IEEE Trans. Robot.}, vol.~40, pp. 3879--3896, Jul. 2024.

\bibitem{le2024contact}
Q.~Le~Lidec, W.~Jallet, L.~Montaut, I.~Laptev, C.~Schmid, and J.~Carpentier, ``Contact models in robotics: a comparative analysis,'' \emph{IEEE Trans. Robot.}, vol.~40, pp. 3716--3733, Jul. 2024.

\bibitem{10384795}
S.~Le~Cleac'h \emph{et~al.}, ``Fast contact-implicit model predictive control,'' \emph{IEEE Trans. Robot.}, vol.~40, pp. 1617--1629, Jan. 2024.

\bibitem{jiang2026tactile}
Y.~Jiang, M.~Yu, Y.~Ren, and X.~Li, ``A tactile-informed bi-level framework with complementary motion-contact planning and tracking for robust model-based in-hand manipulation,'' 2026, \emph{arXiv:2505.04978v2}.

\bibitem{JinW-RSS-25}
W.~Jin, ``Complementarity-free multi-contact modeling and optimization for dexterous manipulation,'' in \emph{Proc. Robot., Sci. Syst.}, Los Angeles, CA, USA, Jun. 2025.

\bibitem{borse2026comfree}
C.~Borse, Z.~Xie, W.-C. Huang, and W.~Jin, ``{ComFree-Sim}: A {GPU}-parallelized analytical contact physics engine for scalable contact-rich robotics simulation and control,'' 2026, \emph{arXiv:2603.12185v2}.

\bibitem{MANO:SIGGRAPHASIA:2017}
J.~Romero, D.~Tzionas, and M.~J. Black, ``Embodied hands: Modeling and capturing hands and bodies together,'' \emph{ACM Trans. Graph.}, vol.~36, no.~6, Nov. 2017, {A}rt. no. 245.

\bibitem{10160251}
L.~Montaut, Q.~L. Lidec, A.~Bambade, V.~Petrik, J.~Sivic, and J.~Carpentier, ``Differentiable collision detection: a randomized smoothing approach,'' in \emph{Proc. IEEE Int. Conf. Robot. Autom.}, London, U.K., May 2023, pp. 3240--3246.

\bibitem{kingma2015adam}
D.~P. Kingma and J.~Ba, ``{Adam}: A method for stochastic optimization,'' in \emph{Proc. Int. Conf. Learn. Represent.}, San Diego, CA, USA, May 2015.

\bibitem{6386109}
E.~Todorov, T.~Erez, and Y.~Tassa, ``{MuJoCo}: A physics engine for model-based control,'' in \emph{Proc. IEEE/RSJ Int. Conf. Intell. Robots Syst.}, Vilamoura-Algarve, Portugal, Oct. 2012, pp. 5026--5033.

\bibitem{Shaw-RSS-23}
K.~Shaw, A.~Agarwal, and D.~Pathak, ``{LEAP Hand}: Low-cost, efficient, and anthropomorphic hand for robot learning,'' in \emph{Proc. Robot., Sci. Syst.}, Daegu, South Korea, Jul. 2023.

\bibitem{9880109}
L.~Yang \emph{et~al.}, ``{OakInk}: A large-scale knowledge repository for understanding hand-object interaction,'' in \emph{Proc. IEEE/CVF Conf. Comput. Vis. Pattern Recognit.}, New Orleans, LA, USA, Jun. 2022, pp. 20\,921--20\,930.

\bibitem{11092663}
P.~Banerjee \emph{et~al.}, ``{HOT3D}: Hand and object tracking in {3D} from egocentric multi-view videos,'' in \emph{Proc. IEEE/CVF Conf. Comput. Vis. Pattern Recognit.}, Nashville, TN, USA, Jun. 2025, pp. 7061--7071.

\bibitem{lu2021systematic}
Q.~Lu, N.~Baron, A.~B. Clark, and N.~Rojas, ``Systematic object-invariant in-hand manipulation via reconfigurable underactuation: Introducing the {RUTH} gripper,'' \emph{Int. J. Robot. Res.}, vol.~40, no. 12-14, pp. 1402--1418, Dec. 2021.

\bibitem{7759617}
J.~Wang and E.~Olson, ``{AprilTag} 2: Efficient and robust fiducial detection,'' in \emph{Proc. IEEE/RSJ Int. Conf. Intell. Robots Syst.}, Daejeon, South Korea, Oct. 2016, pp. 4193--4198.

\bibitem{9681221}
X.~Deng, J.~Geng, T.~Bretl, Y.~Xiang, and D.~Fox, ``{iCaps}: Iterative category-level object pose and shape estimation,'' \emph{IEEE Robot. Autom. Lett.}, vol.~7, no.~2, pp. 1784--1791, Apr. 2022.

\bibitem{9954919}
A.~M. Castro, F.~N. Permenter, and X.~Han, ``An unconstrained convex formulation of compliant contact,'' \emph{IEEE Trans. Robot.}, vol.~39, no.~2, pp. 1301--1320, Apr. 2023.

\bibitem{10161519}
M.~Lee, J.~Lee, and D.~Lee, ``Differentiable dynamics simulation using invariant contact mapping and damped contact force,'' in \emph{Proc. IEEE Int. Conf. Robot. Autom.}, London, U.K., May 2023, pp. 11\,683--11\,689.

\bibitem{rosales2011synthesizing}
C.~Rosales, L.~Ros, J.~M. Porta, and R.~Suárez, ``Synthesizing grasp configurations with specified contact regions,'' \emph{Int. J. Robot. Res.}, vol.~30, no.~4, pp. 431--443, Apr. 2011.

\bibitem{10187696}
N.~A. Piga and L.~Natale, ``Adaptive tactile force control in a parallel gripper with low positioning resolution,'' \emph{IEEE Robot. Autom. Lett.}, vol.~8, no.~9, pp. 5544--5551, Sep. 2023.

\end{thebibliography}
\vfill

\end{document}